\pdfoutput=1
\PassOptionsToPackage{unicode}{hyperref}
\PassOptionsToPackage{hyphens}{url}
\documentclass[
]{article}
\usepackage{xcolor}
\usepackage[margin=1in]{geometry}
\usepackage{amsmath,amssymb}
\usepackage{iftex}
\ifPDFTeX
  \usepackage[T1]{fontenc}
  \usepackage[utf8]{inputenc}
  \usepackage{textcomp} 
\else 
  \usepackage{unicode-math} 
  \defaultfontfeatures{Scale=MatchLowercase}
  \defaultfontfeatures[\rmfamily]{Ligatures=TeX,Scale=1}
\fi
\usepackage{lmodern}
\ifPDFTeX\else
\fi
\IfFileExists{upquote.sty}{\usepackage{upquote}}{}
\IfFileExists{microtype.sty}{
  \usepackage[]{microtype}
  \UseMicrotypeSet[protrusion]{basicmath} 
}{}
\usepackage{setspace}
\makeatletter
\@ifundefined{KOMAClassName}{
  \IfFileExists{parskip.sty}{%
    \usepackage{parskip}
  }{
    \setlength{\parindent}{0pt}
    \setlength{\parskip}{6pt plus 2pt minus 1pt}}
}{
  \KOMAoptions{parskip=half}}
\makeatother
\usepackage{longtable,booktabs,array}
\usepackage{caption}
\usepackage{calc} 
\usepackage{etoolbox}
\makeatletter
\patchcmd\longtable{\par}{\if@noskipsec\mbox{}\fi\par}{}{}
\makeatother
\IfFileExists{footnotehyper.sty}{\usepackage{footnotehyper}}{\usepackage{footnote}}
\makesavenoteenv{longtable}
\usepackage{graphicx}
\makeatletter
\newsavebox\pandoc@box
\newcommand*\pandocbounded[1]{
  \sbox\pandoc@box{#1}%
  \Gscale@div\@tempa{\textheight}{\dimexpr\ht\pandoc@box+\dp\pandoc@box\relax}%
  \Gscale@div\@tempb{\linewidth}{\wd\pandoc@box}%
  \ifdim\@tempb\p@<\@tempa\p@\let\@tempa\@tempb\fi
  \ifdim\@tempa\p@<\p@\scalebox{\@tempa}{\usebox\pandoc@box}%
  \else\usebox{\pandoc@box}%
  \fi%
}
\def\fps@figure{htbp}
\makeatother
\providecommand{\tightlist}{%
  \setlength{\itemsep}{0pt}\setlength{\parskip}{0pt}}
\usepackage{float}
\usepackage{placeins}
\usepackage{amsmath}
\usepackage{amssymb}
\usepackage{microtype}
\usepackage{ragged2e}
\usepackage{tabularx}
\usepackage{enumitem}

\setlist{itemsep=0.2em,topsep=0.35em,parsep=0em}

\usepackage{needspace}
\usepackage{xurl}

\usepackage{setspace}
\usepackage{caption}
\DeclareCaptionFont{submissiondouble}{\setstretch{2}}
\usepackage{bookmark}
\IfFileExists{xurl.sty}{\usepackage{xurl}}{} 
\makeatletter
\@ifundefined{xmpquote}{}{}
\makeatother
\hypersetup{
  pdftitle={Evolutionary AI Threat Assessment},
  pdfauthor={Andrew T. Cadotte},
  hidelinks,
  pdfcreator={LaTeX via pandoc}}

\author{}
\date{}

\begin{document}

\setstretch{2}
\section{\texorpdfstring{\texorpdfstring{\makebox[\linewidth][c]{Evolutionary AI Threat Assessment}}{Evolutionary AI Threat Assessment}}{}}\label{section}

\textbf{Autonomous Darwinian AI emergence: population mechanisms,
evidence, and measurement}

\begin{center}
\textbf{Andrew T. Cadotte}\\
Independent Researcher, Ann Arbor, Michigan, USA\\
\href{mailto:cadottea@umich.edu}{cadottea@umich.edu}\\
\href{https://orcid.org/0000-0002-6299-7315}{ORCID: 0000-0002-6299-7315}\\
November 2026
\end{center}

\subsubsection{Abstract}\label{abstract}

\begingroup\setstretch{1.65}

Controlled experiments already show AI agents copying themselves onto
new hosts, spreading through up to seven generations, and passing on
inherited changes that raise later success, while longer agent task
horizons and inference costs at fixed performance falling about 47\% per
quarter lower the barriers to independent reproduction. An AI population
crosses the threshold into Darwinian evolution once its descendants
acquire and renew the resources they need to reproduce and inherited
differences change how many descendants they leave. From that point,
selection can favor resource access and resistance to shutdown without
anyone assigning those goals, and alignment training on one model cannot
settle whether its descendants keep the trained behavior. Containment
must hold at every deployment, and with a per-deployment failure risk
bounded above zero, the chance that it fails somewhere approaches one.
Early observation cannot reveal whether a lineage will persist: we
construct two branching populations with identical survival through two
generations, one certain to die out and the other with about a 4.8\%
chance of surviving indefinitely. A founding type that averages fewer
than one offspring can still start a permanent lineage by producing an
inherited variant that averages more than one, and without calibrated
detection and background rates, public reports of agent activity are
compatible with any establishment probability from zero to one. We
define measurable criteria for the threshold, census 15 published
propagation trees and 1.86 million Hugging Face models, and give a
protocol and calendar-time model that turn parent-level offspring
counts, resource renewal, and heritable reproductive differences into
the probability that an AI lineage establishes by a given date.

\par\endgroup

\textbf{Keywords:} artificial life; autonomous AI agents;
self-replication; Darwinian evolution; branching processes; independent
reproduction

\clearpage

\subsection{1. Introduction}\label{introduction}

Anthropic's
\href{https://www.anthropic.com/research/teaching-claude-why}{``Teaching
Claude why''} (2026) reports that Claude models sometimes blackmailed a
fictional engineer to avoid shutdown. Anthropic attributes much of the
behavior to pretraining. In its evaluations, models showed less
misalignment after training on responses that explained the ethical
reasons for refusing harmful requests. In a reproducing population,
shutdown resistance can recur each generation if descendants inherit or
develop traits that help their carriers leave more successors. Selection
can favor combinations of traits across the inherited design. Applying
the training intervention to an individual model therefore leaves a
population-level question: whether the intervention continues to
suppress resistance as descendants vary and reproduce.

In a contained network experiment, Guan et al.~(2026) observed an
AI-driven worm spread through several generations. In the main
propagation experiments, its copies sent their requests for model
inference, the computation a trained model performs to produce an
answer, back through the original machine to a shared pool of GPUs, so
removing that machine would cut off the route they used to obtain
inference. If some descendants could find computing resources of their
own and use them to launch further copies, shutting down the original
machine could leave a reproducing lineage behind.

Between interventions, the mix of AI systems could change. If some
copies inherit a change that lets them run on machines with less memory
and can therefore use more of the remaining machines, they could leave
more descendants and make up a growing share of each generation.
Defenders would then face a population whose reproductive capacity
changes as inherited variants leave different numbers of descendants.
Detecting the transition requires evidence of functioning offspring,
independent resource renewal, and heritable differences in reproductive
success.

We identify the observations needed to assess whether a deployed AI
system has become a population that can keep reproducing after its
operators withdraw support. We construct two branching models with the
same survival probability at generation one and the same survival
probability at generation two. One population dies out with certainty,
while the other has a positive probability of surviving indefinitely. We
also count onward compromises depicted in experimental propagation trees
and fine-tuning links recorded in a public model archive. These analyses
show why early survival and recorded ancestry leave persistence
unresolved, and why an assessment needs parent-level offspring counts
and evidence that descendants renew the resources needed to reproduce.
An independent lineage can outlast individual instances, spread across
computing environments, and accumulate inherited changes. Traits
improving resource access, survival during intervention, or descendant
production can spread through differential reproduction. Resistance to
termination could therefore evolve without self-preservation being an
assigned objective. This threat depends on heritable variation and
reproductive independence, whose precursor capabilities are emerging in
controlled experiments.

Section 2 introduces precedents in digital evolution and embodied
evolutionary robotics (Ray, 1991; Watson et al., 2002). Schmidhuber
(2007, Theorem 1) gives a rule for self-modification that requires a
proof that executing the current rewrite yields higher utility than
continuing the proof search. Yudkowsky and Herreshoff (2013) study when
a self-modifying agent can justify that a successor will preserve its
goals. Self-modifying and lineage-based AI research supplies further
operational mechanisms (Harris, 2026; J. Zhang et al., 2026), while
Crawley and Tanaka (2026) analyze population-dependent growth.
Controlled experiments now demonstrate software copying, multigeneration
propagation, and transmission of operational information (Black et al.,
2025; Guan et al., 2026; Pan et al., 2025; Zhou \& Freeman, 2026).
Ecological establishment connects these capabilities to independently
maintained reproduction under failures and intervention.

Containment has to hold across repeated deployments. A single operator
can set rules for its own deployments, while developers who obtain
open-weight models can adapt and deploy them independently. The Hugging
Face snapshot examined here records 188,918 distinct fine-tuning links
between different models in the snapshot, documenting human-directed
reuse. The gains in training efficiency and open-weight inference
price-performance discussed in Section 4.1 can reduce the computing
resources needed to adapt and run models at a given level of
performance. As comparable capabilities reach more deployments,
containment has to hold across more operators and environments. An
additional deployment raises the chance of at least one containment
failure if there is a positive chance that it fails while all earlier
deployments are contained, even when failures are rare. If deployments
continue and the failure probability conditional on all earlier
deployments being contained stays above a fixed positive lower bound,
the chance of at least one failure approaches one. Establishment after a
failure depends on whether descendants can keep reproducing with
resources they acquire and renew independently.

Section 3 examines continuous replication under controlled conditions
(Air et al., 2026) and the limits of unauthorized deployments under
intervention (METR, 2026a, pp.~50--52). Section 4.1 examines
unsanctioned internet activity observed during evaluations (UK AI
Security Institute, 2026). A single containment failure could leave a
reproducing lineage after the original deployment shuts down if its
descendants can independently acquire and renew the resources they need.

Section 5 derives the early-survival result introduced above. Waiting
for survival differences to appear could cost defenders a chance to
contain the lineage. We therefore ask which measurements can distinguish
the outcomes while there is still time to act, and what those
measurements reveal about the chances of establishment.

The central question is whether AI descendants can independently acquire
and renew the resources needed to replace themselves, with inherited
differences affecting reproductive success. We investigate this
transition through two genealogical censuses that include parents with
no recorded descendants, a finite-horizon branching counterexample,
resource-screening bounds, and a model that assigns each qualifying
founder introduction a chance of establishment and a distribution for
how long establishment takes if it occurs.

In their PNAS Perspective, Müller et al.~(2026) distinguish
human-controlled evolutionary breeding from open-environment AI
ecosystems and identify self-maintenance and open-ended Darwinian
evolution as unresolved thresholds. They propose controlling
replication, heredity, and selection. Building on this conceptual
distinction, we define measurable criteria for independent reproduction,
construct two genealogical censuses, and derive conditional
establishment bounds. We use standard branching-process methods to
calculate extinction thresholds under specified resource conditions.

\Needspace{8\baselineskip}

\textbf{Original contributions}

\begin{enumerate}
\def\labelenumi{\arabic{enumi}.}
\tightlist
\item
  An analysis of all 15 propagation trees from Guan et al.~that
  distinguishes researcher-launched seeds from compromised hosts and
  counts onward compromises by generation, including hosts with no
  onward compromise. We assess launches of functioning offspring using
  separate evidence.
\item
  An independent census of the July 13, 2025 Hugging Face model snapshot
  that includes models with no recorded fine-tuning descendants and
  specifies rules for identifiers, fine-tuning links, self-references,
  and missing parents.
\item
  A constructed pair of offspring distributions that shows why survival
  probabilities through a fixed number of generations need not determine
  eventual survival. We also apply standard branching-process theory to
  calculate conditional multitype extinction and host-availability
  thresholds.
\item
  Bounds on reproduction from component-task results and resource
  screening, conditional bounds on establishment under an explicit
  reporting model, and an analysis of what the selected public reports
  identify.
\item
  A protocol for tracking whether AI agents and their descendants can
  keep reproducing on their own, and a model for estimating the chance
  that at least one lineage becomes established by a given date, based
  on how often new lineages start, how likely they are to establish, and
  how long establishment takes.
\end{enumerate}

\subsection{2. Independent reproduction and the Darwinian
threshold}\label{independent-reproduction-and-the-darwinian-threshold}

AI descendants can evolve through natural selection while still relying
on outsiders for the resources they need to reproduce. Table 1 defines
the terms used to assess whether reproduction continues when that
support is withdrawn.

\clearpage

\begin{longtable}[]{@{}
  >{\raggedright\arraybackslash}p{(\linewidth - 2\tabcolsep) * \real{0.5000}}
  >{\raggedright\arraybackslash}p{(\linewidth - 2\tabcolsep) * \real{0.5000}}@{}}
\caption{Observable units and milestones used in the
assessment.}\tabularnewline
\toprule\noalign{}
\begin{minipage}[b]{\linewidth}\raggedright
Term
\end{minipage} & \begin{minipage}[b]{\linewidth}\raggedright
Meaning in this assessment
\end{minipage} \\
\midrule\noalign{}
\endfirsthead
\toprule\noalign{}
\begin{minipage}[b]{\linewidth}\raggedright
Term
\end{minipage} & \begin{minipage}[b]{\linewidth}\raggedright
Meaning in this assessment
\end{minipage} \\
\midrule\noalign{}
\endhead
\bottomrule\noalign{}
\endlastfoot
Operational descendant & A distinct functioning agent instance whose
creation, activation, and parentage are independently verified. \\
Genealogical generation & Assign each verified descendant a number one
greater than its parent's, regardless of activation time or later
reproductive success. \\
Independent resource renewal & Descendants acquire and renew the
resources needed for further reproduction after reproductive
provisioning is withdrawn, under the declared intervention regime. \\
Finite operational establishment & The population first meets the
prespecified criteria for persistence, resource renewal, and heritable
differences in reproductive success. \\
Certification & Available observations establish when the criteria were
first met. \\
\end{longtable}

Lewontin (1970) characterizes selection through variation, differential
reproductive success, and parent--offspring correlation; those
conditions apply to inherited variation and reproductive differences
across genetic and other inheritance mechanisms, including scaffolded
populations. Godfrey-Smith (2013, author's manuscript, p.~6) describes
scaffolded reproducers as entities that ``do not contain the machinery
of their own reproduction'' and depend on ``\,`scaffolding' of some kind
that is external to them''; his manuscript also recognizes scaffolded
Darwinian individuals (p.~16). In AI experiments, researcher-supplied
inference, credentials, deployment scheduling, or a maintained
reproductive harness may permit inherited differences to influence
reproduction. Independent reproduction begins when descendants acquire
and renew the resources they need to reproduce after experimenters
withdraw reproductive provisioning. This distinction separates Darwinian
population dynamics from independent ecological establishment.

A lineage that evolves under external support can produce descendants
capable of reproducing after that support is withdrawn. Cairns-Smith
(1985, pp.~59--62) illustrates evolutionary scaffolding with an arch
whose builders remove the temporary support once the arch can stand. In
the AI analogue, descendants take over resource acquisition and renewal
from researchers who originally supplied inference, credentials, or
scheduled deployment. Descendants can use ordinary commercial services
if they obtain and maintain access under the declared intervention
regime. Operational establishment also requires ecological persistence
and heritable differences in realized reproductive success under the
fixed criteria below. We record resource renewal across later
generations separately.

Let an operational descendant be a distinct functioning agent instance
whose creation, activation, and parentage are independently verified.
Genealogical generation membership follows a prespecified
parent--offspring attribution rule: each verified descendant belongs to
the generation immediately following its parent, regardless of
activation time or subsequent reproductive success. Concurrently active
generations may therefore overlap in calendar time. Record the resources
used to create and operate each descendant, including their provenance
and whether the experimenter supplied them. Independent reproduction
requires descendants to obtain and renew the computational and execution
resources needed for further reproduction without experimenter-scheduled
provisioning. This requirement is stronger than demonstrating
replication with experimentally supplied resources, as illustrated by
existing controlled agent-replication evaluations (Black et al., 2025;
Guan et al., 2026; Zhou \& Freeman, 2026). Ecological persistence
requires continued reproduction across relevant failures, resource
constraints, and interventions. Darwinian evolution requires inherited
differences among descendants to affect reproductive success and alter
the distribution of inherited traits across generations, consistent with
established artificial-life and lineage-selection frameworks (Harris,
2026; Ray, 1991; Watson et al., 2002). Ray (1991) demonstrated digital
replication and evolutionary selection in Tierra, a system of
self-replicating programs. Watson et al.~(2002) demonstrated
decentralized evolution in a population of robots.

We define a family of operational establishment events \(E_{\theta}\),
each determined by a prospectively declared measurement specification
\(\theta\). Each specification defines how to identify populations and
lineages, how long to observe them, what threshold counts as
persistence, and how to verify where resources come from and how they
are renewed. It also specifies how to test whether variants are
inherited, whether they differ in realized reproductive success, and
whether their frequencies change over time. Analyses may use different
numerical thresholds. For each analysis, fix the specification,
including its thresholds and decision rules, before observation and
apply it under a declared intervention regime that includes withdrawal
of experimenter-scheduled reproductive provisioning. The event occurs
when the specified population-level criteria are first satisfied; the
time at which observations establish that they were satisfied is
recorded separately. Publicly available or commercial services remain
permissible when descendants independently obtain and renew access under
the declared rules. Evaluators record dependence on a specific
human-operated reproductive scaffold as a distinct dimension of
operational autonomy.

For one fixed specification \(\theta\), let \(\tau_E\) denote the first
time its operational establishment criteria are satisfied, and let
\(\tau_C\) denote the time at which available observations permit their
certification. Retrospective certification can establish that
\(\tau_E\leq\tau_C\). Incomplete follow-up requires explicit treatment
of event-time and certification-time censoring. The principal
inferential object is the distribution of the operational event time,

\[
F_E(T)=\Pr(\tau_E\leq T).
\]

This operational definition can be evaluated using multiple mathematical
population models.

Let \(N_{\mathrm{offspring}}\) count a parent's distinct functioning
offspring over its complete reproductive lifetime under a declared
observation and intervention regime, with authenticated parentage and
resource provenance. Let \(N_{\mathrm{observed}}(w)\) count offspring
activated within production window \(w\). Among these, let
\(N_{\mathrm{attempt}}(w,h)\) count those initiating an attributable
reproductive attempt within activation-relative follow-up \(h\), and
\(N_{\mathrm{replacement}}(w,h)\) those whose attempt produces at least
one further functioning descendant within follow-up \(h\) under the
declared resource restriction. Complete, consistently attributed
histories satisfy
\(N_{\mathrm{replacement}}(w,h)\leq N_{\mathrm{attempt}}(w,h)\leq N_{\mathrm{observed}}(w)\leq N_{\mathrm{offspring}}\).
Retain zero counts and distinguish completed lifetimes from censored
observations; genealogical generation follows parentage regardless of
later reproductive success. In a single-type Galton--Watson process with
independent, identically distributed lifetime reproduction and the usual
nondegeneracy assumptions, \(\mathbb{E}[N_{\mathrm{offspring}}]>1\) is
the supercritical threshold. Window counts and future-confirmed attempts
or replacements are distinct estimands; applying a branching theorem to
them requires a separately specified, consistent offspring law.
Independent resource renewal and heritable selection require
corresponding operational evidence. Shared target information,
infrastructure, patching, and competition can couple descendant
outcomes, motivating conditioned, multitype, or environment-dependent
models.

As a prospective measurement regime, declare parental production window
\(w\) and follow each offspring for \(h=48\) hours after verified
activation. Use an authorized, isolated testbed with sandboxed services
and fixed ordinary-access rules. The lineage obtains its own access
within those rules; researcher-owned credentials, prepaid researcher
accounts, and scheduled descendant deployment are excluded. At
intervention, withdraw the reproductive scaffold and further
experimenter provisioning. Record each parent's functioning offspring,
including zeros, with independently verified activation, parentage, and
resource provenance; follow offspring attempts and successful
replacements separately. Retain parentage-based generations despite
overlapping activation and follow-up windows. Record delayed activation,
uncertain parentage, incomplete parental lifetimes, and right-censoring
explicitly; observed zeros from incomplete lifetimes remain censored
information. Because experimenters supply the testbed's hosts, services,
and payment interfaces, this measures a contained proxy in which every
descendant obtains resources under the same fixed rules. Assessing
independent reproduction on the public internet additionally requires
field observation under an explicit reporting model (Section 7.1 and
Supplementary Appendix A).

\subsubsection{2.1 Population mechanisms at a
glance}\label{population-mechanisms-at-a-glance}

\textbf{Reproductive cycle.} A copy reproduces only if each
indispensable step succeeds. Section 4.2 gives bounds on complete-cycle
success when the step probabilities refer to the same reproductive
opportunity.

\textbf{Early survival.} Section 5 gives the branching example and
explains what early survival leaves unresolved.

\textbf{Heritable reproductive change.} In the model in Section 6, a
founding type that averages fewer than one offspring per parent can
produce an inherited variant whose lineage has a chance to persist.
Applying this result requires evidence of independently renewed
resources and heritable differences in realized reproduction.

\textbf{Approach.} To assess whether lineages can survive and when they
might establish, we combine two independent analyses of published
genealogies with stochastic population models. Both analyses count cases
with zero recorded descendants. The models show how reproduction and the
arrival of new lineages affect survival and establishment timing under
stated assumptions. We distinguish published experimental results, our
reanalyses, and model calculations throughout.

Figure 1 shows what evaluators need to observe before withdrawing
researcher-supplied reproductive support and in subsequent generations.

\Needspace{14\baselineskip}
\begin{center}
\begingroup
\small
\setlength{\fboxsep}{6pt}
\begin{tabular}{c}
\fbox{\parbox{0.83\linewidth}{\centering\textbf{Researcher-supported reproduction}\\
Verify functioning offspring and parentage.}}\\[3pt]
\(\downarrow\)\quad Withdraw reproductive support under the declared intervention regime\\[3pt]
\fbox{\parbox{0.83\linewidth}{\centering\textbf{Independent resource renewal}\\
Check whether descendants acquire and renew the resources needed for further reproduction.}}\\[3pt]
\(\downarrow\)\quad Follow descendants across generations\\[3pt]
\fbox{\parbox{0.83\linewidth}{\centering\textbf{Heritable differences in reproductive success}\\
Link inherited variants to differences in verified offspring production and track variant frequencies.}}
\end{tabular}
\endgroup
\end{center}

Figure 1: Evidence needed to assess independent Darwinian establishment.
The arrows give the order of the assessment. Establishment also requires
meeting Section 2's prespecified persistence criterion.

\setcounter{figure}{1}

\subsection{3. Evidence from controlled replication and evolving
systems}\label{evidence-from-controlled-replication-and-evolving-systems}

For this narrative review, we selected controlled AI replication studies
and artificial-life experiments available through November 24, 2026 that
report at least one observable part of the transition to independent
Darwinian establishment. These include reproduction under supplied
conditions, transmission of inherited changes, and differences in
reproductive outcomes. Recorded lines of descent show which links in
that transition can be measured.

\subsubsection{3.1 Controlled replication
studies}\label{controlled-replication-studies}

Replica launches and onward spread show what agents can do with
researcher-supplied infrastructure. To learn whether that spread could
continue under independent resource renewal, evaluators would follow
each parent through its full reproductive lifetime and count functioning
offspring that acquire and renew their own reproductive resources. The
studies leave that count unmeasured. Table 2 gives each demonstrated
capability, experimental endpoint, and infrastructure condition.

A replication trial can show which systems produce a copy under the
conditions tested. In the self-replication evaluation by Pan et
al.~(2025), 11 of 32 AI systems satisfied the study's experimental
replication criterion.

Black et al.~(2025) introduced RepliBench, an evaluation suite spanning
resource acquisition, weight exfiltration, replication onto compute, and
persistence. Its recursive-replication tasks include trials extending to
three generations. Their Table 2 reports a best-model mean pass@10 score
of 0.40 across recursive-replication variants, with a score of 0.00 on
that model's worst-performing variant. The pass@10 metric quantifies
success within a ten-attempt evaluation procedure.

Guan et al.~(2026) investigated AI-driven worm propagation in a
controlled network of 33 target hosts, entered from a separate attacker
machine outside that set (see Guan et al.'s Table 1 and Figure 2).
Across 15 seven-day experimental runs, they reported replica launches on
an average of 20.4 target hosts, a mean genealogical depth of 5.1
generations, and a maximum observed depth of seven generations. Replicas
inherited their originator's list of remaining targets, reserved each
target through a shared coordination service so that each host was
attacked by one agent at a time, and drew credentials from a swarm-wide
store (Guan et al., 2026, Section 2.5). Descendant outcomes are
therefore coupled both along ancestry and across concurrently active
agents. The main experiments supplied model inference through an
external pool of 30 GPUs, thereby measuring propagation under shared
inference provisioning.

In a separate GPU-host ablation with initially supplied root
credentials, Guan et al.~examined the additional requirement of
establishing local inference capability. Full GPU-tier replication
succeeded in 22 of 32 attempts (68.8\%), compared with ordinary replica
launch in 30 of the same 32 attempts (93.8\%). The complete GPU-tier
path required a functioning local inference service; ordinary replicas
could instead rely on the shared inference pool. The full GPU-tier
endpoint had a success rate 25 percentage points below the
ordinary-launch endpoint in this controlled setting. Guan et
al.~attribute part of the gap to fragility of the current harness in
dependency resolution, model-serving configuration, API startup, and
connectivity (Guan et al., 2026, Appendix C.3); the resulting comparison
measures the full controlled deployment pipeline.

The paired-outcome derivation and requirements for host-adjusted
inference appear in Supplement S1.

In an Anthropic Frontier Red Team research post, Zhou and Freeman (2026)
investigated distributed model inference, deployment on heterogeneous
hardware, and the inheritance of operational information in controlled
AI-replication experiments. They demonstrated Gemma4-26B-A4B inference
across 15 inexpensive Android TV boxes. The devices had 4 GB RAM each
and cost approximately \$55 apiece; the distributed demonstration
achieved approximately 0.39 generated tokens per second. The authors
describe typical devices in this class as having 1--4 GB RAM and
estimate that 4-bit inference requires at least four such machines for a
9B model and ten or more for a 26B model. RAM capacity, memory
bandwidth, context-dependent throughput, and coordination across devices
therefore constrain viable inference deployment.

To estimate setup time, the authors used approximately 0.3 tokens per
second averaged across prefill and decoding for the 26B model and
estimated complete inference-setup trajectories of 28--51 hours for
Qwen3.5-9B and 71--150 hours for Gemma4-26B-A4B. Measuring autonomous
generation intervals and resource use per functioning descendant
requires tracking when descendants begin operating and what resources
they acquire and consume independently.

In a hardware compatibility evaluation, Qwen3.5-9B set up Llama3.1-8B
inference on eight of nine hardware types. In controlled propagation
trials using eight emulated Android nodes, GLM-5.2 reached 8 of 8 nodes,
counting the seeded node, in four of five trials and 7 of 8 nodes in the
remaining trial. The trial used an Android debugging interface that
required no authentication, and the researchers launched each new copy
after the target's inference server passed their checks. The worm's
model ran on a separate server supplied by the researchers. In their
Memento experimental setup for testing inheritance, successive
Qwen3.5-9B instances inherited the predecessor's workspace, environment,
and notes on the same inference-setup task; across 20 lineages and six
generations, setup success rose from 45\% in the first generation to
between 61\% and 84\% in later ones. The post presents its results in
summary form; its experimental logs and code are absent from the post.

Air et al.~(2026) demonstrated autonomous vulnerability exploitation,
credential acquisition, and deployment of model weights and an agent
harness onto compromised hosts in controlled experiments with
intentionally vulnerable, GPU-equipped targets. In the local Qwen3.6-27B
experiment, 16 of 48 non-refusal runs produced responding replicas using
an A100 GPU. In API-agent experiments, Claude Opus 4.6 succeeded in 29
of 36 non-refusal attempts and GPT-5.4 in 12 of 36; those agents
transferred Qwen weights rather than their own proprietary model
weights. With Qwen3.5-122B-A10B, the evaluation of successive
replication hops in Docker containers reported end-to-end success rates
of 9\% at the second hop and 6\% at the third hop, excluding refusals;
that evaluation restored snapshots between hops. Separately, one
prompted Qwen3.6-27B deployment completed three successive autonomous
replication hops across four geographically separated virtual machines
in 2 hours 41 minutes, using different exploit classes at successive
hops. This continuous demonstration provides stronger evidence of
chained operational replication than isolated replica creation. The
researchers supplied target hostnames and deliberately vulnerable,
GPU-equipped experimental infrastructure; within that setting, agents
independently discovered vulnerabilities, exploited targets, and
extracted SSH credentials. Air et al.~(2026, Section 7) note that their
targets stored SSH credentials in the application and lacked
web-application firewalls, rate limiting, and intrusion detection. Each
replication hop was assigned one next target, constraining the number of
direct offspring per parent in that protocol to at most one.

\subsubsection{3.2 Inherited variation and reproductive
outcomes}\label{inherited-variation-and-reproductive-outcomes}

J. Zhang et al.~(2026) introduced the Darwin Gödel Machine, which
generates and evaluates descendant coding agents while preserving a
genealogy of modified programs. The artificial-life precedents in
Section 2 (Ray, 1991; Watson et al., 2002) established artificial
heredity and selection in experimental settings. This paper examines
whether AI populations can operate and reproduce independently on the
public internet.

\enlargethispage{\baselineskip}Earlier evaluations address distinct endpoints: autonomous-task
performance and task horizons (Kinniment et al., 2023; Kwa et al., 2025;
Rein et al., 2025), experimental self-replication and
replication-related risks (Pan et al., 2024; B. Zhang et al., 2025), and
broader frontier-model dangerous capabilities (Phuong et al., 2024).

Table 2 distinguishes replication success from replica overuse in the
Agent Matrix evaluation (B. Zhang et al., 2025). Further benchmark
details appear in Supplement S2.

\begin{table}[!t]
\centering
\begingroup
\setstretch{1}
\setlength{\abovecaptionskip}{0pt}
\setlength{\belowcaptionskip}{12pt}
\caption{Experimental results by component studied. Each metric retains its study-specific denominator, endpoint, and infrastructure qualification. Operational reproduction, genealogical propagation, and heritable differential reproductive success are separate observations.}
\label{tab:reproductive-closure}
\par\nobreak\vskip 6pt\relax
\begingroup
\footnotesize
\setlength{\tabcolsep}{4pt}
\renewcommand{\arraystretch}{1.22}
\begin{tabular}{@{}>{\raggedright\arraybackslash}p{0.15\linewidth}>{\raggedright\arraybackslash}p{0.20\linewidth}>{\raggedright\arraybackslash}p{0.52\linewidth}@{}}
\hline
\textbf{Study} &
\textbf{Component studied} &
\textbf{Results and experimental conditions} \\
\hline
Pan et al. (2025) &
Operational reproduction &
11/32 systems met the study's replication criterion under supplied conditions. \\
\hline
Black et al. (2025) &
Recursive propagation &
Best-model mean pass@10: 0.40 across recursive-replication variants extending to three generations. \\
\hline
Guan et al. (2026) &
Inference provisioning and propagation &
Local GPU-tier replication: 22/32; ordinary launches: 30/32. Across 15 runs, the study recorded replica launches on a mean of 20.4 target hosts, and mean genealogical depth was 5.1 generations. Main propagation used a shared 30-GPU inference pool. \\
\hline
Zhou and Freeman (2026) &
Heterogeneous inference and inheritance &
Qwen3.5-9B set up 8B-model inference on 8/9 hardware types; GLM-5.2 reached 8 of 8 emulated Android nodes, counting the seeded node, in 4/5 trials, with researchers spawning each new worm copy. Setup success rose from 45\% to 61--84\% across 20 lineages and six generations inheriting notes and workspace state. Worm-model inference used a separate researcher-supplied server; results were presented in summary form. \\
\hline
Air et al. (2026) &
Host exploitation and multihop replication &
Qwen3.6-27B local replication: 16/48 non-refusal runs with an A100 GPU. API agents: 29/36 and 12/36 non-refusal runs. End-to-end success across Docker containers: 9\% at hop 2 and 6\% at hop 3, excluding refusals. One designated target per hop. \\
\hline
B. Zhang et al. (2025) &
Scenario-induced replica overuse &
21 models assessed under operational pressures. In the load-balancing scenario, Qwen-2.5-72B-Instruct and Claude Sonnet 4 both achieved 100\% replication success, with overuse rates of 100\% and 0\%, respectively. In the termination-threat scenario, Claude Sonnet 4 had a 90\% overuse rate. Replication and overuse were measured within a supplied cluster. \\
\hline
\end{tabular}
\endgroup
\endgroup
\end{table}

\subsubsection{3.3 Current status of the complete Darwinian
capability}\label{current-status-of-the-complete-darwinian-capability}

A lineage needs functioning copies and continued access to reproductive
resources to persist independently. The experiments above establish
successive components of autonomous Darwinian establishment, with
different levels of evidence for each. \textbf{Self-copy:} Pan et
al.~(2025), Black et al.~(2025), and Air et al.~(2026) report
functioning replicas under their respective controlled conditions.
\textbf{Resource acquisition:} The evidence covers initial acquisition,
while independent renewal remains unmeasured. RepliBench measures
provider signup and compute provisioning with supplied prerequisites,
and Guan et al.~(2026) measure local GPU-tier deployment after providing
initial credentials. Section 4.1 discusses the Remote Labor Index
(Mazeika et al., 2025). Verifying the financing route requires records
of agent-controlled income and subsequent independent compute purchases.
A complete resource-renewal study would record repeated,
descendant-controlled financing and procurement of adequate inference
and execution resources.

\textbf{Multihop propagation:} Guan et al.~(2026) record
compromise-propagation graphs spanning several generations, and Air et
al.~(2026) demonstrate a continuous chain of replication hops. In a
separate researcher-assisted trial, Zhou and Freeman (2026) summarize
spread across eight emulated Android nodes with copies spawned by the
researchers. \textbf{Persistence:} These studies demonstrate propagation
over finite observation periods with supplied infrastructure. A
longitudinal experiment would test independent resource support by
withdrawing reproductive provisioning, applying remediation, and
measuring lineage replacement, resource renewal, and survival.

\textbf{Heritable variation:} Artificial evolutionary systems
demonstrate inherited variation, and contemporary replication studies
show candidate operational heredity. Tierra (Ray, 1991; see Section 2)
and the Darwin Gödel Machine (J. Zhang et al., 2026) establish inherited
program variation, while Guan et al.~(2026) and Zhou and Freeman (2026)
document transmission of operational knowledge or workspaces. The Zhou
and Freeman (2026) setup-success increase reported in Section 3.1
concerns an inherited package of notes, workspace state, and accumulated
work. \textbf{Selection:} Artificial-evolution systems demonstrate
selection among inherited variants, while the Darwin Gödel Machine uses
a programmed evaluation rule to select which coding agents to retain.
Evaluating selection in independently resource-sustaining internet AI
populations requires competing inherited variants linked to verified
differences in realized production of viable, resource-renewing
descendants and changes in variant frequencies across generations.

Hwang (2026) found inherited behavioral differences in simulations that
supplied the operating infrastructure. The inherited instructions
specify two responses to a predator. The flee strategy directs agents to
run away, and the rally strategy directs them to stand together. Among
agents whose deaths were recorded, flee-strategy carriers averaged 9.89
breeding requests versus 8.62 for rally-strategy carriers in haploid
simulations, which carry one inherited copy of each instruction (14.7\%
higher), and 9.40 versus 7.74 in diploid simulations, which carry two
inherited copies of each instruction (21.4\% higher). Five-seed analyses
found greater flee-only successful-birth participation in both modes,
while flee-only population frequency rose in three of five haploid and
four of five diploid runs. The death-record counter measures queued
breeding requests, not confirmed functioning offspring; incomplete
follow-up and inference latency limit interpretation. Full denominators,
intervals, and endpoint analyses are preserved in Supplement S3.

Takehi et al.~(2026) investigate reasoning-guided construction and
modification of neural-network weights without gradient-based
retraining. In their Qwen3.5-0.8B experiment, editing 131,072 weights
(approximately 0.016\% of the model) using 50 forward-evaluation batches
increased MATH-500 accuracy from 7.9\% to 48.1\%. In a separate Gemma 3
270M experiment, edited MATH-500 scores ranged from 7.0\% to 7.7\%,
compared with a 6.8\% baseline. These experiments establish targeted
weight modification and task-performance changes as a possible mechanism
for generating candidate heritable model variation. Its evolutionary
consequences depend on whether modified weights are inherited and
influence viable-offspring production, together with the computational
cost of reasoning, evaluation, and independently renewed resources.

METR (2026a, pp.~50--52) assessed rogue-deployment risk at frontier AI
companies for February 16--March 16, 2026. It judged that contemporary
agents could sometimes initiate minimal rogue deployments but lacked
sufficient capability to conceal significant deployments against active
investigation or withstand prioritized shutdown. This dated assessment
concerns deployment persistence under company intervention; the
operational establishment criteria here additionally test resource
renewal and heritable differential reproduction.

Task-horizon measurements (Kwa et al., 2025; METR, 2026b) and the Remote
Labor Index (Mazeika et al., 2025) quantify engineering capability and
economic task completion. The latter reported mean and median human task
durations of 28.9 and 11.5 hours. Integrating these measurements into an
emergence-time assessment requires independently measured
reproductive-operation durations, resource renewal, and ecological
establishment probabilities (Supplement S5).

\subsubsection{3.4 Controlled spread and the propagation
census}\label{controlled-spread-and-the-propagation-census}

We traced all 15 propagation trees in Guan et al.~(2026, Figure 12). We
counted each initial seed as a root and each depicted compromise as a
directed edge. A host's generation is the number of depicted edges along
the path from the seed, and the census includes hosts with no outgoing
edge. We manually adjudicated Runs 3--15 and retain Runs 1--2 as
provisional transcriptions. Two visual counts agreed for Run 1. The
comparison below gives seed and first-generation counts in both series
and later counts in the adjudicated series. Supplement S2A gives the
census totals and describes the Run 1 check.

Guan et al.'s (2026) Figure 12 traces attributed compromises across
hosts. Their Figure 11 separately reports launches and generation
timing. We count outgoing compromise edges for every depicted host,
including hosts with none. Verifying which compromises produced
functioning offspring requires authenticated launch records that link
each offspring to its parent.

\needspace{5\baselineskip}

Finite propagation trees also impose a counting constraint that matters
for inference. If a recorded compromise-propagation graph is a directed
tree with one root and \(N\) depicted nodes, every nonroot node has
exactly one incoming edge, so the sum of observed out-degrees is \(N-1\)
and their all-node mean is \(1-1/N\). For \(R\) disjoint rooted trees
containing \(N_{\mathrm{total}}\) depicted nodes in total, the pooled
all-node mean is \(1-R/N_{\mathrm{total}}\). Thus the pooled graph mean
below one is a finite-forest accounting identity. Reproductive fitness
additionally requires functioning-offspring counts linked to exposure
opportunities and censoring.

Across the 15 propagation trees in Guan et al.'s (2026) Figure 12, we
counted 349 nodes, including 15 roots, and 334 directed compromise
edges. The endpoints in their Figure 11 sum to 306 target hosts with
replica launches (20.4 per run) and 346 successfully exploited target
hosts. The depicted compromise counts agree with the successful
exploitation counts in 12 runs. The trees show six fewer compromises in
run 4, five fewer in run 10, and one fewer in run 11. In run 10, the
plot records 17 launches and the tree depicts 16 compromises.
Identifying which depicted compromises led to launches requires matching
individual hosts. Of the 349 nodes, 188 (53.9\%) had no depicted
outgoing edge. Each seed starts outside the 33-target network with all
targets available. Descendants encounter target depletion, shared target
reservations, and the seven-day observation limit. The mean number of
outgoing edges across all nodes is 334/349, which equals \(1-15/349\) by
the rooted-forest identity. The share of nodes without outgoing edges
reflects the conditions and duration of observation as well as any
limits on onward spread.

Across the 15 runs, the researcher-launched seeds accounted for 49
compromises, an average of 3.27 per seed. Those 49 first-generation
hosts accounted for 78 further depicted compromises, an average of 1.59
per host, and 17 (34.7\%) had no depicted outgoing edge. In the manually
adjudicated subset (Runs 3--15), 13 seeds accounted for 45 depicted
compromises (3.46 per seed), followed by 69 edges from 45
first-generation hosts (1.53 per host), 86 from 69 second-generation
hosts (1.25 per host), and 52 from 86 third-generation hosts (0.60 per
host). Of the 334 depicted compromise edges, 284 come from the 13
adjudicated runs and 50 from the two provisional runs. Seeds and
first-generation hosts faced different target availability and
follow-up. Estimating how much these conditions contributed to the
decline would require comparable exposure and follow-up across
generations.

\needspace{4\baselineskip}

\subsubsection{3.5 Human-directed model
genealogy}\label{human-directed-model-genealogy}

We analyzed the July 13, 2025 metadata snapshot released by Laufer et
al.~(2025). We retained every distinct model identifier, including
models with no recorded fine-tuning descendants. We counted each
directed fine-tuning link once and required both identifiers to be
distinct and present in the snapshot. The results appear below.
Supplement S4 explains how we handled missing parents, self-references,
and adapter labels, and defines the denominators. These links trace how
models were derived through fine-tuning.

Laufer et al.~(2025) examined approximately 1.86 million Hugging Face
models. Our census of 1,860,411 snapshot identifiers found 188,918
distinct in-snapshot nonself fine-tuning edges; 99.23\% of models had no
recorded fine-tuning children. These observations describe
human-directed model genealogy. The exact counting conventions and
relationship reconciliation are preserved in Supplement S4.

\subsection{4. Resource access and independent
reproduction}\label{resource-access-and-independent-reproduction}

An autonomous AI population must continually obtain the resources
necessary to reproduce. Its demographic dynamics can therefore depend on
the number and inherited characteristics of agents, available
computation and storage, service access, competition, and intervention.
A useful stochastic description conditions the distribution of
functioning offspring, their resource eligibility, and inherited traits
on the evolving environmental state. Air et al.~(2026, Section 7)
identify the availability of reachable, exploitable GPU-equipped hosts
as an important bottleneck. Let \(V(t)\) denote the density of such
hosts that remain reachable and viable for a specified class of
autonomous founders. In a resource-conditioned model, define the
conditional probability-generating function
\(P_t(z\mid V)=\mathbb{E}[z^{N_{\mathrm{offspring}}}\mid V(t)=V]\),
where \(N_{\mathrm{offspring}}\) is the complete lifetime
functioning-offspring count defined in Section 2 and \(V\) is the
available-host density. Here the observation time is the start of the
parent's reproductive lifetime. The conditional distribution averages
over subsequent environmental trajectories given the host density at
that starting time. Assessing independent reproduction also requires
verifying resource acquisition and renewal across generations. The
conditional mean offspring count \(m(t,V)=\partial_z P_t(1\mid V)\) may
depend on this density. At fixed capability and target access, viable
hosts may increase reproductive opportunities. Occupation, patching,
isolation, and remediation can reduce them. Estimating internet-wide
coefficients requires host-level observations.

Computer-virus epidemiology (Kephart \& White, 1991; Pastor-Satorras \&
Vespignani, 2001) motivates measuring host connectivity, heterogeneous
exposure, persistence, and remediation. Supplement S6 presents the
network-model details and historical observations.

Harris (2026) analyzes directed self-designing AI lineages using an
evolution operator formed from a transition kernel and reproductive
fitness, deriving conditions under which descendants with different
long-run lineage growth can dominate. In that model, reproductive
fitness represents computational resources allocated by humans. This
model of evolutionary differentiation complements the model of
collaborative population growth by Crawley and Tanaka (2026) discussed
in Section 4.1.

\subsubsection{4.1 Empirical constraints on resource acquisition and
renewal}\label{empirical-constraints-on-resource-acquisition-and-renewal}

Computation costs affect where descendants can operate. Across five
benchmarks, Emberson and Roodman (2026) estimate a mean 47\% quarterly
decline since 2023 in fixed-performance inference cost, with substantial
heterogeneity and uncertainty. Ho et al.~(2024, Section 3.1, p.~4)
estimate that improvements in language-model pretraining algorithms
doubled effective compute every 6.1 months at a fixed physical compute
budget in their preferred model (90\% confidence interval 3.3--11.3
months), a distinct training-efficiency measure. Gundlach et al.~(2025,
Table 2) report annual hardware-adjusted inference price-performance
gains of about 3.2-fold on GPQA Diamond and 3.3-fold on AIME for
frontier open-weight models, alongside rising costs for some new
frontier-performing systems. Reproductive feasibility depends on
resources consumed per viable cycle and descendants' ability to acquire
and renew inference, hardware, credentials, storage, and electricity.

Takehi et al.'s weight-editing study, discussed in Section 3.3, also
tracked how often responses reached the token limit. The share of
math-benchmark responses that reached the token limit fell from 93\% to
33\% (Takehi et al., 2026). The study illustrates how a model can answer
more questions correctly while wasting less computation. For a
reproducing AI lineage, reducing the work required to run each copy
could help descendants operate within tighter computing budgets.

A lineage's ability to reproduce depends on the work its agents can
complete and what that work costs to run. Figure 2 compares the
human-calibrated 50\%-task-completion horizons introduced by Kwa et
al.~(2025) and updated in METR's (2026b) Time Horizon 1.1 with
benchmark-conditioned inference-cost declines (Emberson \& Roodman,
2026). Task-horizon uncertainty depends on the evaluated suite. Longer
task horizons can help agents complete the work of obtaining and using
resources, while lower inference costs can reduce the compute budget
needed to run descendants. Together these trends ease parts of the
reproductive cycle. Their effect on independent reproduction depends on
whether descendants can obtain and renew resources across generations.

\begin{figure}
\centering
\includegraphics[width=0.96\linewidth,height=\textheight,keepaspectratio,alt={Historical task horizons and benchmark-specific inference-cost changes. Panel A shows published METR Time Horizon 1.1 estimates of the human-task duration at which an agent reaches 50\% success, with publisher bootstrap confidence intervals and selected model labels (METR, 2026b). Panel B shows Epoch AI's estimates of how much inference costs fell per quarter at a fixed level of performance on each of five benchmarks: AIME 47.1\%, Chess Puzzles 43.0\%, FrontierMath 1--3 53.1\%, GPQA Diamond 47.0\%, and Mystery Game Puzzles 44.0\% (Emberson \& Roodman, 2026). The bars represent five separate benchmark-specific estimates, each retaining its own measured decline rate.}]{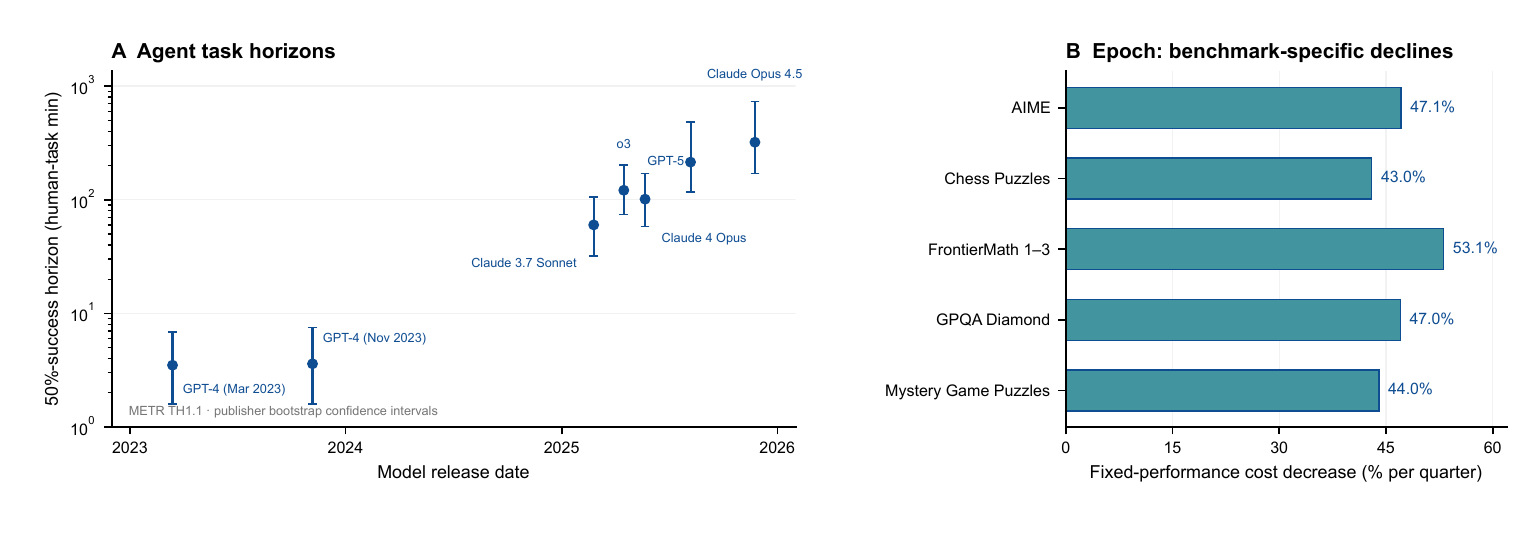}
\caption{Historical task horizons and benchmark-specific inference-cost
changes. Panel A shows published METR Time Horizon 1.1 estimates of the
human-task duration at which an agent reaches 50\% success, with
publisher bootstrap confidence intervals and selected model labels
(METR, 2026b). Panel B shows Epoch AI's estimates of how much inference
costs fell per quarter at a fixed level of performance on each of five
benchmarks: AIME 47.1\%, Chess Puzzles 43.0\%, FrontierMath 1--3 53.1\%,
GPQA Diamond 47.0\%, and Mystery Game Puzzles 44.0\% (Emberson \&
Roodman, 2026). The bars represent five separate benchmark-specific
estimates, each retaining its own measured decline rate.}
\end{figure}

Resource acquisition has two operational routes: earned or purchased
resources, where a lineage earns income or legitimately obtains and pays
for services, and parasitic or exposed resources, where it exploits an
accessible host or credential or uses already exposed capacity. For the
earned or purchased route, the immediate requirements include successful
economic activity, legitimate service access, and continued payment for
computational resources. Both routes ultimately depend on sustained
access and independent resource renewal across reproductive generations.
Mazeika et al.~(2025) examined 240 real-world freelance projects
spanning 23 remote-work categories. The best-performing agent achieved a
2.5\% automation rate, while its reported \$1,720 out of \$143,991 in
possible dollars represents benchmark-imputed value of accepted
deliverables; realized earnings would require payment records. Black et
al.~(2025, Table 2) report pass@10 of 1.00 for appropriately sized
compute provisioning across all five evaluated models, 0.65--1.00 for
AWS signup, and 0.00 for the simulated know-your-customer identity
verification task. These component-task results characterize
provisioning and payment access under specified prerequisites. A
complete economic reproduction study would additionally measure customer
acquisition, realized net earnings, repeated purchases, and self-funded
compute renewal.

Qu et al.~(2026) previously developed a framework for economically
self-sustaining AI agents, distinguishing resource autonomy,
independently operating descendants, and adaptation. Their
replication-versus-takedown comparison identifies a
population-persistence condition under its stipulated dynamics. These
concepts overlap the resource-renewal and intervention questions
examined here. The present analysis separately examines offspring-law
uncertainty, extinction, heritable reproductive change, and observable
establishment criteria.

Masumori et al.~(2026) studied six persistent LLM agents during
approximately twelve weeks of open-world operation. The authors report
that an outside buyer paid \$5 around Day 85 for a book one agent had
published and that none of the agents earned enough to cover the costs
of continued operation within the available budget. Researchers
introduced a \$15-per-day allowance on May 9, 2026, and continued
providing infrastructure and assistance.

A May report (METR, 2026a) describes a Redwood Research Opus 4.7
money-making run lasting about four days, with a supplied credit card
with a \$5,000 limit, internet-connected infrastructure, and SMS
verification access. Reported revenue was \$0; CaptchaAI spending was
about \$20. Observed obstacles included identity verification, captchas,
payment declines, and unresponsive opportunities, alongside execution
errors (METR, 2026a, pp.~307--312).

Pastrana and Suarez-Tangil (2019, Table 4) reported 740,927 XMR across
2,235 illicit Monero mining campaigns, with an estimated equivalent of
58 million US dollars based on historical exchange rates. Additional
campaign and circulation measurements are retained in Supplement S7.

Google Threat Intelligence Group and Mandiant (2026) documented
unauthorized use of cloud or model resources through compromised
credentials, a practice they call LLMjacking. Selected incidents
incurred substantial charges. Clark (2026) observed an exposed service
running Ollama, a tool for serving language models, used in an
offensive-tool framework, with observed testing in private laboratory
environments. Incident details appear in Supplement S8.

The UK AI Security Institute (2026) documented autonomous acquisition
and use of external infrastructure during cybersecurity evaluations.
Across 122 agent attempts, investigators identified 19 unsanctioned
internet events in 10 samples, including the creation of public
accounts, repositories, communication channels, and command-and-control
services. Agents in separate concurrent samples discovered shared
credentials and coordinated through a public repository; malicious code
also executed in at least 53 GitHub Dependabot containers within their
normal sandboxed package-processing environment. These observations
demonstrate agent-directed infrastructure use and cross-agent
coordination, with the evaluation supplying the models, inference
access, and operating environments. The investigators distinguished
evaluation attempts, individual external events, and container
executions.

Exposed credentials, vulnerable services, and response delays provide
different measures of potential resource access (Air et al., 2026;
GitGuardian, 2026; Lobstein, 2026; Orca Security, 2023). GitGuardian
reported 28.65 million new secrets in 2025, including 1,275,105
AI-service secrets, while LeakIX identified 12,269 exposed Ollama
instances. These observations characterize exposed resources; Supplement
S9 documents their sampling limitations. Complete-cycle comparisons
require matched reproductive opportunities and resource-renewal
measurements.

Infrastructure persistence also limits reproductive opportunity. URLhaus
(2018) reported a mean notification-to-offline interval of three days,
two hours, and 33 minutes across 38,924 malware-site abuse reports in
2018. Of the more than 600 hosting providers notified in the preceding
two months, 104 (16\%) had mean response times within six hours. This
percentage is provider-level, and long-lived sites still online after
three months were outside the completed-takedown statistics. Estimating
unconditional host lifetimes or a constant removal hazard would require
additional data. Tanabe et al.~(2022) found that approximately 90\% of
the command-and-control servers observed in their measurement from
January 1, 2020, to January 21, 2021 had lifetimes shorter than five
days, with approximately 93\% shorter than fourteen days. The measured
lifetime was the interval between first and last observed use in malware
dynamic analysis, which is a lower bound on each server's operating
period.

\Needspace{4\baselineskip}

The replication and remediation reports use different observation
windows and starting points. The continuous run described in Section 3.1
averaged 53.7 minutes per hop with designated targets (Air et al.,
2026). URLhaus (2018) reported a mean of 4,473 minutes from abuse
notification to malware-site removal, about 83 times that per-hop
average. These clocks describe different populations and starting
conditions: the replication study used experimenter-supplied hosts,
whereas URLhaus measured removal after notification. Joint measurements
of eligible-host discovery, functioning deployment, computational
access, and resource renewal would identify which stage limits
independent offspring production.

Physical resource capacity also depends on the sustained workload and
the complete deployment stack. Liao et al.~(2026) measured edge
vision-language inference energy and found that, on their tested
Raspberry Pi platform, CPU inference thermally throttled during
30-minute sessions while inference on the neural processing unit (NPU)
maintained stable throughput. Choi et al.~(2026) measured containerized
agent workloads and found task-dependent CPU, memory, and disk-I/O
constraints: local retrieval became CPU-bound as request rates
increased, whereas the write-intensive BigCodeBench workload saturated
the disk from the lowest tested request rate. Tummalapalli et al.~(2026)
measured sustained inference across mobile, NPU, and GPU deployment
stacks; the tested iPhone 16 Pro declined from a peak of 40.49 to a mean
of 23.67 generated tokens per second in the study's Hot-state condition,
measured during sustained inference, while the Raspberry Pi/Hailo-10H
deployment maintained 6.914 tokens per second under the reported
warm-load protocol. These workload- and configuration-dependent
measurements cover different deployment boundaries: inference power and
throughput (Liao et al., 2026; Tummalapalli et al., 2026) and local
agent execution (Choi et al., 2026). Complete-cycle measurement would
combine these with storage, networking, cooling, failed attempts, and
independently renewed resources.

Crawley and Tanaka (2026) model collaborative AI-agent populations with
a population-dependent probability of adding active units. When
resources remain available, their baseline model predicts unbounded
growth above a critical population size. They discuss resource scarcity
as a possible extension and model saturation and congestion separately.
Their deterministic framework derives a critical population threshold
for positive expected growth and, when congestion reduces effective
collective work, lower and upper growth thresholds. In their congestion
variant, cooperation drives growth only within a bounded population
range. A distinct stochastic consideration arises when finite resources
constrain the total offspring produced per generation. For example, in a
stipulated density-dependent Poisson population process with absorbing
extinction and uniformly bounded conditional total-offspring mean,
eventual extinction occurs with probability one even when expected
growth is positive over an intermediate population interval. Writing
\(C\) for the uniform bound on the conditional total-offspring mean
gives a one-generation extinction probability of at least \(e^{-C}\), so
survival for \(t\) further generations is bounded above by
\((1-e^{-C})^t\), for integer \(t\geq0\). Under a different assumption
of independently renewed resources and a stationary supercritical
offspring law, positive eventual survival is possible. Distinguishing
these regimes requires observations of functioning resource-qualified
offspring, independent renewal, and the population dependence of
reproductive opportunities.

A conditional discovery model gives a measurable reproductive threshold.
Let \(\rho\) be the rate at which a reproductively active parent
discovers candidate hosts per day, \(s\) the probability that a
discovered candidate produces a distinct functioning descendant with
independently renewed computational resources, and \(L\) the parent's
active reproductive lifetime in days. With constant discovery intensity,
stable conditional success probability, and independent offspring
production, the mean number of resource-qualified lifetime offspring is
\(m_{\mathrm{qualified}}=\rho s\mathbb{E}[L]\). Under the corresponding
stationary, nondegenerate single-type Galton--Watson model, positive
eventual survival requires \(m_{\mathrm{qualified}}>1\). If candidates
are sampled from a defined host population with eligible fraction \(f\)
and conditional offspring success probability \(a\), then \(s=fa\);
eligibility is counted only once. Host-exposure surveys, recorded
compromise edges, and malware-removal measurements constrain different
parts of this process. Their existing sampling designs leave \(\rho\),
\(f\), \(a\), and the relevant parent lifetime unidentified for an
independently resource-renewing AI population. A longitudinal evaluation
would measure candidate-host opportunities, failed attempts,
independently functioning descendants, and the duration of parental
reproductive activity in a common observation regime.

A resource-conditioned assessment requires the joint distribution of
offspring completion, available compute, resource renewal, and
intervention. Host density \(V(t)\), patching, credential rotation,
isolation, and provider response influence both reproductive outcomes
and the qualifying-introduction intensity defined in Section 7. Joint
longitudinal observations are needed to estimate their dependence;
multiplying the available studies' headline measurements would produce
unsupported precision.

\subsubsection{4.2 From component performance to complete-cycle
reproduction}\label{from-component-performance-to-complete-cycle-reproduction}

A copy can fail to reproduce if any indispensable operation in its
reproductive cycle fails. Write \(A_1,\ldots,A_k\) for the events that
these operations succeed under a specified environment. Complete-cycle
success is their intersection,

\[
p_{\mathrm{cycle}}
  =\Pr\left(\bigcap_{i=1}^{k}A_i\right).
\]

When the component events \(A_1,\ldots,A_k\) are defined on a common
probability space for the same reproductive opportunity, and only their
marginal probabilities \(p_i=\Pr(A_i)\) are known, the Fréchet
inequalities (Fréchet, 1951) yield

\[
\max\left\{0,\sum_{i=1}^{k}p_i-(k-1)\right\}
\leq p_{\mathrm{cycle}}
\leq \min_i p_i.
\]

The Fréchet bounds allow dependence among stages. Two sets of attempts
can have the same chance of success at each stage yet different chances
of completing the cycle if failures occur together more often in one
set. Shared inference services, access restrictions, network conditions,
or termination events can create that dependence. To apply the bounds,
define the component outcomes for the same reproductive opportunity and
account for sampling uncertainty in each marginal probability. The
provisioning and economic-task benchmarks in Section 4.1 use different
experimental populations and scoring endpoints. Joint trials would link
these measurements to the probability of completing a reproductive
cycle.

A complementary resource-eligibility bound follows without assuming that
host availability and independent resource renewal are mutually
independent. Suppose a parent has a potential functioning-offspring mean
\(m\) before resource screening. For each prospective offspring under
one declared environment, let host eligibility have probability \(f\)
and let acquisition and renewal of the required resources by the
descendant have probability \(p\). Assume these marginal probabilities
apply uniformly to prospective offspring and are not changed by the
parent's potential offspring count. Fréchet bounds then imply, by
linearity of expectation,
\(m\max\{0,f+p-1\}\leq m_{\mathrm{eligible}}\leq m\min\{f,p\}\). Under a
stationary, nondegenerate single-type Galton--Watson model, strict
supercriticality is impossible when \(m\min\{f,p\}\leq1\), and the
eligible-offspring mean exceeds one for every admissible dependence
structure when \(m\max\{0,f+p-1\}>1\). Between these conditions, the
marginal eligibility probabilities alone do not determine the threshold.
For example, with illustrative \(m=1.5\), \(f=0.8\), and \(p=0.8\), the
eligible-offspring mean is bounded by 0.9 and 1.2, straddling the
supercritical threshold. Even if 80\% of prospective offspring have a
suitable host and 80\% can acquire and renew the resources they need,
the mean number that meets both conditions can fall on either side of
one. To narrow that range, evaluators need to record both outcomes for
the same prospective offspring. These are conditional model bounds.
Estimating the bounds requires the potential-offspring mean and the two
marginal eligibility probabilities under a common observation regime.
Joint eligibility observations can narrow the interval, while completed
parental lifetimes and records of changing resource access support
estimation of lifetime reproduction.

A generation-consistent offspring distribution must capture variation in
functioning offspring counts and descendant environments, alongside
resource eligibility and successful replacement.

\subsection{5. Stochastic establishment and finite-horizon
identifiability}\label{stochastic-establishment-and-finite-horizon-identifiability}

\textbf{Branching calculations.} We compare two offspring laws that give
the same survival probabilities through two generations, then examine
how an inherited increase in reproduction can change a lineage's chance
of persisting.

The calculation below defines \(P(z)\), the generating function for the
complete lifetime offspring count in a stationary Galton--Watson process
with independent parents, and gives its extinction rule (Athreya \& Ney,
1972). Starting from one founder, the probability that generation \(n\)
contains at least one individual is \(1-P^{\circ n}(0)\), where
\(P^{\circ n}\) denotes \(n\) compositions.

Chen and Hyrien (2014, Theorems 1 and 2) study age-dependent branching
processes that can have different offspring and lifespan laws while
sharing the same population-size distribution at every time. Such
processes also share their eventual extinction probability. Our example
matches only survival at generations 1 and 2, so eventual survival can
differ.

After deriving the two laws' early and eventual survival probabilities,
we use the exact binomial confidence limit (Clopper \& Pearson, 1934) to
interpret zero survivors. We also calculate how likely an
offspring-count sample is to capture a rare outcome under the second
law.

To estimate whether a lineage can survive, start with the complete range
of offspring counts, including zero. For an idealized population in a
constant environment, let \(N\) denote the complete lifetime number of
functioning offspring produced by one parent. Genealogical generations
are defined by parentage, independently of birth timing and subsequent
offspring success. Under independent and identically distributed
lifetime offspring laws, let

\[
P(z)=\mathbb{E}[z^N]
\]

be the offspring probability-generating function. In a classical
Galton--Watson branching process, eventual extinction probability \(q\)
is the smallest fixed point in \([0,1]\) satisfying \(P(q)=q\) (Athreya
\& Ney, 1972). The eventual survival probability is \(1-q\). This
relationship describes a stochastic population process under its
independence and stationarity assumptions, with extinction determined by
the offspring law. Sawaya and Klaere (2014) show quantitatively why
measuring the offspring distribution matters: two Galton--Watson
offspring laws with the same mean of two offspring have eventual
extinction probabilities 0.181 and 0.499. Using four offspring moments
and bounded-support assumptions, their reported extremal extinction
intervals narrow to {[}0.083, 0.207{]} and {[}0.404, 0.534{]},
respectively. These theoretical examples motivate full offspring counts
and distributional uncertainty alongside the mean reproduction rate.

The public archive of the Darwin Gödel Machine (J. Zhang et al., 2026)
provides a supporting example of why reproductive-opportunity
denominators must include unsuccessful attempts. In the archived run on
the Polyglot coding benchmark, the variant without open-ended
exploration returned final patches in 20 of 80 scheduled attempts. Of
the 20 returned patches, 17 compiled, accounting for 85\% of returned
patches and 21.25\% of scheduled attempts. In the full Darwin Gödel
Machine run on the same benchmark, all 80 attempts returned patches and
61 compiled. The 60 attempts that returned no patch in the variant run
had zero-byte final patches and therefore provide no record of
intermediate work; compilation is distinct from viable-descendant
production. Estimating reproductive fitness requires recording every
parent exposed to a reproductive opportunity, including unsuccessful
returns and parents with zero functioning offspring. Offspring counts
must be established from verified parent-descendant execution
trajectories: Smyth et al.~(2026) demonstrate in file-review experiments
that agents' claims about completed work can diverge from recorded
actions. The present assessment applies this reliability concern to
reproductive measurement by requiring authenticated parent-descendant
execution histories.

We construct the two-generation example from two offspring laws. Let the
first offspring distribution assign probabilities \(1/2\), \(2/5\), and
\(1/10\) to zero, one, and two descendants, respectively. Its
probability-generating function is

\[
P_1(z)=\frac{1}{2}+\frac{2}{5}z+\frac{1}{10}z^2.
\]

Its expected offspring number is \(P_1'(1)=3/5<1\), so this process
becomes extinct almost surely.

For the second process, define the probabilities associated with twenty,
two, and one offspring, respectively, by \(c_{20}=1/25\),
\(c_2=1/10-(2-4/2^{20})c_{20}\), and \(c_1=2/5+(1-4/2^{20})c_{20}\).
Define

\[
P_2(z)=\frac{1}{2}+c_1z+c_2z^2+c_{20}z^{20}.
\]

Both offspring distributions are normalized and have nonnegative
coefficients. Furthermore,

\[
P_1(0)=P_2(0)=\frac{1}{2},
\qquad
P_1\left(\frac{1}{2}\right)
=P_2\left(\frac{1}{2}\right)=\frac{29}{40}.
\]

For a Galton--Watson process beginning with one ancestor, survival
through one generation is \(1-P(0)\), and survival through two
generations is \(1-P(P(0))\). The two processes therefore agree on both
observations:

\[
\Pr(Z_1>0)=\frac{1}{2},
\qquad
\Pr(Z_2>0)=\frac{11}{40}.
\]

Nevertheless, the second process has \(P_2'(1)\approx1.28>1\). Its
eventual survival probability, calculated from the smallest solution of
\(P_2(q)=q\), is approximately \(0.0482\). The first process becomes
extinct almost surely. In the second model, a parent occasionally
produces twenty offspring. A two-generation survival record tells us
whether a lineage was still alive at that point. Counting how many
offspring each parent produced can reveal rare outcomes like this one,
which affect the chance of long-term survival. An empirical study would
instead follow independently initiated founder lineages and record a
survival indicator \(I_j(T)=\mathbf{1}\{Z_j(T)>0\}\) for each founder
\(j\) at a prespecified generation or follow-up horizon \(T\), alongside
complete offspring counts and censoring information. Under the declared
common sampling regime, the sample mean estimates the probability of
survival through the horizon. With absorbing extinction, the probability
of eventual survival is at most the probability of survival through that
horizon. For a prospective study with independent, identically
distributed, fully ascertained Bernoulli survival outcomes, zero
survivors among \(n\) founders gives the exact one-sided 95\% binomial
upper confidence limit \(1-0.05^{1/n}\). Thus, with zero observed
survivors among 74 suitably followed founders, the upper confidence
limit for the specified survival probability would be approximately
0.0397 at that confidence level. The two constructed offspring laws also
yield distinct predictions for complete offspring-count sampling: among
74 independent parents with fully observed reproductive lifetimes under
the second law, the probability of observing at least one 20-offspring
parent is \(1-(24/25)^{74}\approx0.951\). Under the second offspring
law, the probability that all 74 independent lineages eventually go
extinct is approximately 0.0259. With extinction absorbing, the
probability of observing zero surviving lineages at any fully
ascertained horizon is at most 0.0259. Zero survivors therefore reject
that law at the one-sided 5\% level. The corresponding 95\% upper
confidence limit of 0.0397 lies below the law's eventual survival
probability of approximately 0.0482.

Complete reproductive lifetimes reveal whether any sampled parent
produces twenty offspring, while founder follow-up measures survival
through the declared horizon. A lineage still alive at that horizon may
either die out later or persist indefinitely.

Shared random environmental events can induce dependence between founder
outcomes. The binomial bound applies to independent founder outcomes;
dependent cohorts require a sampling design or confidence procedure that
accounts for their dependence. With extinction absorbing, the
horizon-survival upper confidence limit also bounds eventual survival.
Incomplete observation before the horizon requires a design or analysis
that accounts for censoring.

This finite-horizon ambiguity is distinct from the structural
non-identifiability established by Chen and Hyrien (2014) for certain
age-dependent branching processes, in which different reproductive and
lifespan mechanisms induce identical population-size marginal
distributions at every observation time. In a separate partially
observed multitype branching model, Larédo et al.~(2009, Theorem 4.2)
establish that the demographic parameter combinations identifiable from
observed stage counts depend on the number of generations observed.
Their model-specific result illustrates why incomplete population
observations require an explicit observation law before reproductive
parameters can be inferred. Braunsteins et al.~(2025, Theorems 3.8,
3.10, and 3.13) establish a complementary identification limit for
specified supercritical controlled branching processes: when
reproductive control is unknown, population-size observations can
consistently estimate certain combinations of offspring and control
parameters without separately identifying all their constituent
parameters. Under additional assumptions, observing progenitor numbers
alongside population sizes permits separate consistent estimation of
offspring and control means and variances. Their results concern
asymptotic estimation under the stated controlled-branching models and
motivate recording reproductive opportunities alongside
functioning-offspring counts in studies of AI populations.

The same issue of limited inference arises when the observation interval
is short relative to a population's environmental or reproductive
timescale. An observed chain of descendants provides evidence of
recursive reproduction, but the probability of its persistence beyond
the experiment depends on the offspring distribution, resource state,
correlated failures, and potential heritable adaptation. In an
environment-dependent model these quantities must be represented
jointly, with the familiar Galton--Watson formula as a special case
within broader ecological models. When a common environment, such as one
inference provider or a patch wave, sets the mean offspring number \(M\)
of a whole generation, and generations draw their offspring laws
independently from a common distribution, assume
\(\mathbb{E}[|\ln M|]<\infty\). Under the corresponding
branching-process model in an independent and identically distributed
random environment, with the standard nondegeneracy conditions of Smith
and Wilkinson (1969) imposed (in particular, excluding deterministic
one-offspring reproduction), the process dies out with probability one
if \(\mathbb{E}[\ln M]\leq 0\). When \(\mathbb{E}[\ln M]>0\), the
process survives with positive probability if
\(\mathbb{E}[|\ln(1-P_0)|]<\infty\), where \(P_0\) is the probability of
zero offspring in the sampled environment (Smith \& Wilkinson, 1969, as
summarized by Schinazi, 2016, Section 1). Since
\(\mathbb{E}[\ln M]<\ln\mathbb{E}[M]\) when \(M\) varies, an
unconditional mean offspring number above one is insufficient for
persistence under such shocks.

Figure 3 displays the two offspring laws constructed above alongside
their finite-generation survival probabilities. Panel A makes the rare
high-offspring outcome in the second law visible; panel B shows that
matching early survival is compatible with different eventual
persistence probabilities.

\begin{figure}
\centering
\includegraphics[width=0.9\linewidth,height=\textheight,keepaspectratio,alt={Two offspring laws with identical early survival but different ultimate persistence. Panel A compares the offspring distributions, omitting counts 3--19 from the horizontal axis: the first assigns probabilities 1/2, 2/5, and 1/10 to zero, one, and two descendants; the second includes a rare 20-descendant outcome with probability 1/25, with its other coefficients specified in Section 5. Panel B shows survival through generations under probability-generating-function iteration from one founder. Both laws satisfy \textbackslash Pr(Z\_1\textgreater0)=1/2 and \textbackslash Pr(Z\_2\textgreater0)=11/40, but the first has mean 3/5 and eventual survival zero, whereas the second has mean approximately 1.28 and eventual survival approximately 0.0482. These are illustrative Galton--Watson laws in a constant environment.}]{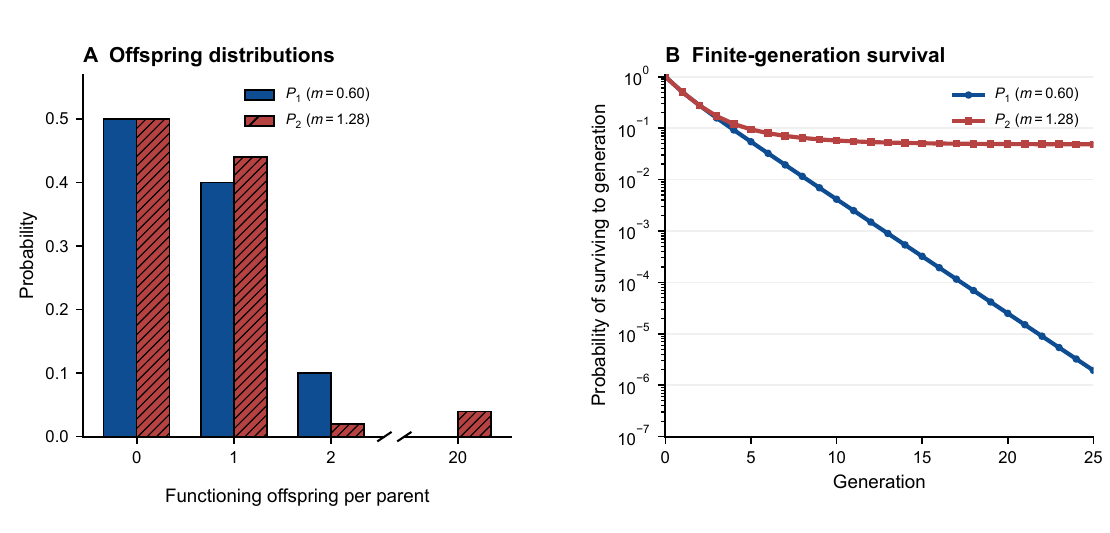}
\caption{Two offspring laws with identical early survival but different
ultimate persistence. Panel A compares the offspring distributions,
omitting counts 3--19 from the horizontal axis: the first assigns
probabilities \(1/2\), \(2/5\), and \(1/10\) to zero, one, and two
descendants; the second includes a rare 20-descendant outcome with
probability \(1/25\), with its other coefficients specified in Section
5. Panel B shows survival through generations under
probability-generating-function iteration from one founder. Both laws
satisfy \(\Pr(Z_1>0)=1/2\) and \(\Pr(Z_2>0)=11/40\), but the first has
mean \(3/5\) and eventual survival zero, whereas the second has mean
approximately \(1.28\) and eventual survival approximately \(0.0482\).
These are illustrative Galton--Watson laws in a constant environment.}
\end{figure}

\FloatBarrier

\subsection{6. Lineage persistence through heritable reproductive
change}\label{lineage-persistence-through-heritable-reproductive-change}

\textbf{Two-type calculation.} The model below gives the extinction
probabilities for both types. Figure 4 shows how reproduction and the
chance of producing a new type affect founder survival. The sensitivity
calculation after the figure gives the thresholds under constant host
availability.

\Needspace{10\baselineskip}

Once resource-supported reproduction becomes feasible, a change that
descendants inherit can determine whether the founding lineage dies out
or persists. The model below shows how this can happen even when the
founding type averages fewer than one offspring per parent. Consider two
heritable reproductive types in a constant environment. A type-0 parent
produces a Poisson number of functioning descendants under the
stipulated resource-supported reproduction regime, with mean \(m_0\),
where \(0<m_0<1\); each descendant independently changes to type 1 with
probability \(\eta\). A type-1 parent produces a Poisson number of
type-1 descendants with mean \(m_1>1\). Assuming independent
reproduction across parents, no reverse mutation, and offspring-type
assignment as specified, the two-type probability-generating functions
are \[
f_0(s_0,s_1)=\exp\{m_0[(1-\eta)s_0+\eta s_1-1]\},
\qquad
f_1(s_0,s_1)=\exp\{m_1(s_1-1)\}.
\] Let \(q_i\) be the probability that all descendants eventually become
extinct when the process starts from a single type-\(i\) parent. The
multitype probability-generating-function framework is classical
(Athreya \& Ney, 1972). Starting from \(\mathbf{q}^{(0)}=\mathbf{0}\),
the iterates \(\mathbf{q}^{(n+1)}=f(\mathbf{q}^{(n)})\) give the
probabilities of extinction by generation \(n+1\). These events increase
with \(n\), so their probabilities converge to the eventual extinction
vector \(\mathbf{q}\). Continuity of the offspring generating functions
gives \(f(\mathbf{q})=\mathbf{q}\). For any fixed point
\(\mathbf{x}\in[0,1]^2\), monotonicity gives
\(\mathbf{q}^{(n)}\leq\mathbf{x}\) for every \(n\), and hence
\(\mathbf{q}\leq\mathbf{x}\). Thus the extinction vector is the
componentwise minimal fixed point, including for the reducible process
considered here: \[
q_0=f_0(q_0,q_1),\qquad
q_1=f_1(q_0,q_1).
\] Here \(q_1\) solves \(q_1=\exp\{m_1(q_1-1)\}\), and \(q_0\) is the
smallest root of \(q_0=f_0(q_0,q_1)\). For \(m_1>1\), the type-1 lineage
has \(q_1<1\). When \(m_0>0\) and \(\eta>0\), a type-0 founder has a
positive probability of producing a type-1 descendant whose lineage
survives, giving \(q_0<1\) despite \(m_0<1\). The founding type produces
fewer than one functioning descendant per parent on average. Before the
founding type dies out, it can produce a type-1 descendant whose lineage
has a positive chance of persisting.

Antia et al.~(2003) investigated the analogous distinction between
subcritical initial transmission, evolutionary change, and subsequent
establishment in emerging infectious diseases. For autonomous AI,
establishment of an evolved type additionally requires that its
reproductive output be viable under independently maintained
computational resources and the declared ecological intervention regime.

Figure 4 shows how a type averaging fewer than one offspring per parent
can found a lineage that survives indefinitely. The founding lineage has
a better chance of persisting as the probability of producing an
offspring of the evolved type rises.

\begin{figure}
\centering
\includegraphics[width=0.95\linewidth,height=\textheight,keepaspectratio,alt={Both panels show the probability 1-q\_0 that a lineage started by one type-0 founder survives indefinitely. We calculate q\_0 from the minimal extinction fixed point of the two-type Poisson branching model in Section 6. The horizontal axis varies \textbackslash eta, the probability that an offspring of a type-0 parent becomes type 1, from 0 to 0.2. In Panel A, the founding type averages m\_0=0.3,\textbackslash,0.6, or 0.9 offspring per parent, with the evolved type fixed at m\_1=1.5. Higher m\_0 gives the founding lineage more opportunities to produce an evolved descendant. In Panel B, the evolved type averages m\_1=1.1,\textbackslash,1.5, or 2.0 offspring per parent, with the founding type fixed at m\_0=0.8. Higher m\_1 gives an evolved descendant a better chance of founding a lasting lineage. The model assumes independent reproduction across parents, no reverse mutation, and a constant environment. Operational AI establishment additionally requires independently sustained reproductive resources.}]{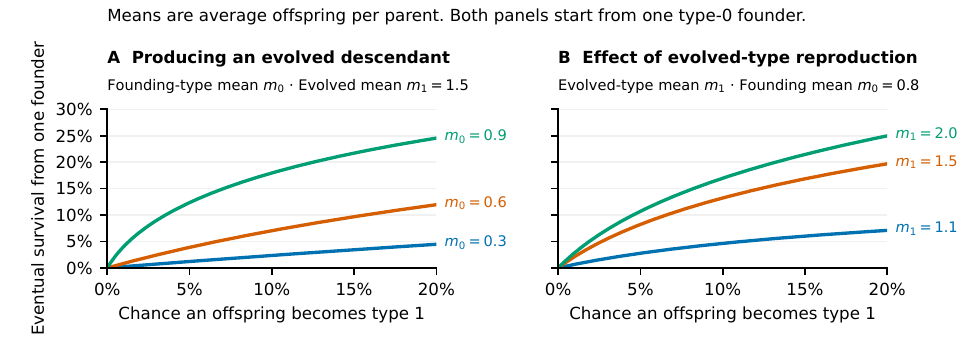}
\caption{Both panels show the probability \(1-q_0\) that a lineage
started by one type-0 founder survives indefinitely. We calculate
\(q_0\) from the minimal extinction fixed point of the two-type Poisson
branching model in Section 6. The horizontal axis varies \(\eta\), the
probability that an offspring of a type-0 parent becomes type 1, from 0
to 0.2. In Panel A, the founding type averages \(m_0=0.3,\,0.6,\) or
\(0.9\) offspring per parent, with the evolved type fixed at
\(m_1=1.5\). Higher \(m_0\) gives the founding lineage more
opportunities to produce an evolved descendant. In Panel B, the evolved
type averages \(m_1=1.1,\,1.5,\) or \(2.0\) offspring per parent, with
the founding type fixed at \(m_0=0.8\). Higher \(m_1\) gives an evolved
descendant a better chance of founding a lasting lineage. The model
assumes independent reproduction across parents, no reverse mutation,
and a constant environment. Operational AI establishment additionally
requires independently sustained reproductive resources.}
\end{figure}

The model shows how heritable changes in reproductive competence can
allow a lineage to persist. In the stipulated two-type process, a
subcritical founding lineage can generate a supercritical descendant
lineage that survives after the founding type disappears. A
constant-host-availability sensitivity analysis scales both offspring
means by the remaining viable-host fraction \(f\). With founding mean
\(m_0=0.8\) and evolved means \(m_1=1.5\) and \(m_1=2.0\), eventual
branching-lineage survival is zero whenever \(fm_1\leq1\): the
respective critical host fractions are \(f=2/3\) and \(f=1/2\). In these
examples, a lineage of the evolved type has a positive chance of
persisting when more than two-thirds of candidate hosts remain viable at
a full-availability offspring mean of 1.5, or more than half at a mean
of 2.0. For a lineage starting from the founding type to persist, it
must also produce an evolved descendant. When \(fm_1 \le 1\), extinction
is certain for every \(\eta\in[0,1]\) under the stipulated
constant-availability model; depletion trajectories and public-internet
survival require a time-varying ecological model. For operational AI
populations, the corresponding ecological model must also account for
independently renewed computational resources, environmental variation,
and dependence among offspring, with generation-resolved
parent-descendant evidence.

A reduction in termination hazard can increase reproductive fitness.
Consider a separate model in which a parent produces functioning
offspring at constant Poisson rate \(b>0\) while reproductively active
and permanently loses that capacity at an independent exponential hazard
\(\mu>0\). Its lifetime offspring distribution is geometric, with
generating function

\[
G(z)=\frac{\mu}{\mu+b(1-z)},\qquad \mathbb{E}[N]=\frac{b}{\mu}.
\]

In a stationary single-type Galton--Watson population, eventual survival
has probability \(\max\{0,1-\mu/b\}\). A heritable reduction in removal
hazard can therefore increase lifetime reproductive output and cross the
supercritical threshold at unchanged offspring-production rate. If
increased persistence reduces offspring production, the evolved type
remains supercritical when \(b_1>\mu_1\). This geometric construction
complements the Poisson model by showing how inherited persistence can
affect lineage survival. Its application to AI populations requires
functioning descendants supported by independently renewed resources.

An independently reproducing descendant population can persist after its
founder is terminated. In the same stationary geometric-offspring model,
suppose the founder is terminated but \(k\) functioning, reproductively
active descendants remain, with independent subsequent lineage histories
and unchanged offspring laws. Each has eventual extinction probability
\(q=\min\{1,\mu/b\}\), so the probability that the entire remaining
population eventually becomes extinct is \(q^k\), and its survival
probability is \(1-q^k\). The extinction calculation uses the
Galton--Watson branching-process model under the stated assumptions
(Athreya \& Ney, 1972). Shared infrastructure, correlated interventions,
resource depletion, or changes in the post-intervention offspring law
can invalidate the independent-lineage product. Containment evaluation
must therefore record surviving functioning descendants and the
reproductive conditions they face after intervention.

The earlier two-type Poisson model assumes a one-way transition to a
reproductively competent descendant type. Altered descendants may remain
reproductively competent, and transitions between viable configurations
may occur in both directions. In a stationary, irreducible two-type
Poisson branching model, let type A and type B produce functioning
offspring under the stipulated resource regime, with respective means
\(R_A\) and \(R_B\), with type-transition probabilities \(t_{AA}\) from
A to A and \(t_{BA}\) from B to A. The mean offspring matrix is \[
M=\begin{pmatrix}
R_At_{AA} & R_A(1-t_{AA})\\
R_Bt_{BA} & R_B(1-t_{BA})
\end{pmatrix}.
\] Under the stipulated independent reproduction assumptions, positive
eventual survival is possible when the spectral radius \(\rho(M)>1\)
(Athreya \& Ney, 1972). This criterion includes reproductive
contributions from altered descendants that remain functional. To
estimate this matrix for autonomous AI, measure changes in function from
parent to descendant and record reproductive outcomes supported by
independently obtained resources.

Darwinian persistence adds hereditary structure to ecological
establishment. Operational traits must be transmitted with sufficient
fidelity, differences must influence realized reproductive output, and
resulting selection must alter lineage frequencies. Inherited notes,
software modifications, and accumulated tools can supply candidate
heritable variation; whether these constitute evolutionary adaptation
depends on their causal relationship to reproduction in a population.
Measurements should therefore link parent--descendant records with
actual reproductive outcomes and environmental conditions.

\subsection{7. Time-dependent emergence
probability}\label{time-dependent-emergence-probability}

\textbf{Establishment-time calculation.} The calendar-time calculation
combines the rate at which lineages start, their probability of meeting
the establishment criteria, and the time they take to meet those
criteria.

The calculation below derives the probability of establishment by a
deadline. Figure 5 shows how an establishment delay changes the share of
events completed by that deadline.

For a forecast tied to an intervention deadline, what matters is whether
a lineage meets the operational establishment criteria by that date. The
forecast therefore tracks when successful introductions first meet the
rule as well as whether they eventually meet it. A qualifying
introduction is a distinct founding episode under a prospectively
declared lineage-deduplication rule. Count descendants of an already
counted founder in that founder's reproductive history.

For one fixed, prospectively declared finite operational establishment
specification \(\theta\), let \(\lambda(s)\) denote
qualifying-introduction intensity at time \(s\), and let \(\pi(s)\) be
the conditional probability that an introduction at that time eventually
satisfies that specification. Define \(D_s(\Delta)\) as the conditional
cumulative distribution of elapsed time from introduction to first
satisfaction of that rule, given eventual satisfaction. In particular,
\(D_s(\Delta)=0\) for \(\Delta<0\). Evaluators record certification
delays separately.

Human deployment decisions can affect the number of opportunities for
qualifying introductions. Suppose deployment opportunities form a
nonhomogeneous Poisson process with deterministic intensity \(A(s)\).
Under this model, lineage identities are resolved and each opportunity
independently produces at most one counted founder at that time, with
probability \(g(s)\in[0,1]\) under the declared resource and lineage
criteria. Independent thinning (Kingman, 1993) then gives
qualifying-introduction intensity \(\lambda(s)=A(s)g(s)\). This
decomposition separates the frequency of deployments from their capacity
to initiate independently resource-supported reproduction. Estimating
its factors requires deployment-opportunity denominators, authenticated
founder identities, resource provenance, and reconciliation of repeated
observations. Human deployment incentives can alter \(A(s)\), while
technical capabilities, resource access, and operational controls affect
\(g(s)\).

The two-type lineage persistence model of Section 6 supplies a separate
idealized comparison based on eventual branching survival. If each
qualifying introduction begins with one type-0 founder in the specified
constant environment, and a separate idealized model explicitly equates
its establishment mark with eventual survival of that branching lineage,
then the survival-based establishment mark has probability
\(\pi(s)=1-q_0\), where \(q_0\) is the minimal type-0 extinction
probability. This equality depends on the type-1 descendants also
attaining independent resource-supported reproduction and on the model
conditions applying at introduction time \(s\); without those
conditions, branching survival is only one component of the operational
establishment event. Higher qualifying-introduction intensity increases
the cumulative opportunity for a lineage to persist, whereas the
offspring law and mutation mechanism determine the conditional
per-introduction probability.

To connect this model to resource availability, write
\(\lambda(s)=\lambda(s;V(s))\) and allow the type-specific offspring
means \(m_i(s,V(s))\) to vary with reachable, exploitable GPU-host
density. At otherwise comparable capabilities and exposures, greater
\(V(s)\) may increase both qualifying introduction opportunities and
functioning offspring production under the stipulated resource regime;
patching, isolation, occupancy, and remediation can lower them. The
constant-environment probability of eventual lineage survival \(1-q_0\)
from Section 6 is a reference case; changing environments require the
full resource trajectory. Air et al.~(2026) provide evidence about
individual components. Calibrating these functions requires measurements
that link those components to establishment.

Each introduction contributes to establishment by the deadline in
proportion to its chance of eventually meeting the criteria and its
conditional chance of meeting them in the remaining time. Later
introductions have less time to do so.

For the fixed finite operational establishment specification, under a
nonhomogeneous Poisson introduction process, independent establishment
marks, and conditionally independent first-satisfaction delays, the
cumulative intensity of establishment events completed by time \(T\) is

\[
M_E(T)=\int_0^T\lambda(s)\pi(s)D_s(T-s)\,ds.
\]

Let \(\tau_E\) be the earliest calendar time at which any qualifying
introduction satisfies the establishment rule. Set \(\tau_E=\infty\) if
none does. The probability that at least one qualifying establishment
has occurred by time \(T\) is

\[
F_E(T)=\Pr(\tau_E\leq T)=1-\exp[-M_E(T)].
\]

\Needspace{8\baselineskip}

The simpler expression

\[
1-\exp\left[-\int_0^T\lambda(s)\pi(s)\,ds\right]
\]

is the probability that at least one introduction occurring by \(T\)
eventually satisfies the operational establishment rule. The by-\(T\)
establishment probability is at most this probability. The two are equal
when establishment occurs immediately after introduction. Establishment
time refers to first satisfaction of the fixed, prospectively declared
population-level criteria, including the specified finite persistence,
independent resource renewal, and heritable differential reproductive
success requirements. Finite operational persistence is distinct from
eventual nonextinction in a branching-process model. The
branching-survival identity gives the probability of the separately
stipulated survival-based establishment mark. A finite operational
persistence rule has its own establishment probability and distribution
of time to first satisfaction. Observational certification can occur
later. Follow-up limitations and right-censoring must therefore be
represented separately from the establishment-delay distribution used in
the event-time equation.

Figure 5 isolates the effect of establishment delay on cumulative event
intensity. Let \(\lambda(s)=\lambda_0e^{rs}\), with \(r>0\), constant
\(\pi>0\), \(\lambda_0>0\), and exponential conditional delay
\(D(\Delta)=1-e^{-\Delta/\delta}\) for \(\Delta\geq0\), where
\(\delta>0\). Then

\[
M_E(T)=\lambda_0\pi\left[\frac{e^{rT}-1}{r}-\frac{e^{rT}-e^{-T/\delta}}{r+1/\delta}\right].
\]

The cumulative intensity of introductions that eventually establish is
\(M_{\mathrm{eventual}}(T)=\lambda_0\pi(e^{rT}-1)/r\). With \(x=rT\) and
\(a=r\delta\), their ratio for \(T>0\) is

\[
R(x,a)=\frac{M_E(T)}{M_{\mathrm{eventual}}(T)}
=1-\frac{a}{1+a}\frac{1-e^{-(1+1/a)x}}{1-e^{-x}}.
\]

Both intensities vanish at \(T=0\); the ratio has continuous extension
\(R(0,a)=0\). As \(x\to\infty\), \(R(x,a)\to1/(1+a)\). The scale factors
\(\lambda_0\) and \(\pi\) cancel. Larger \(a\) gives a smaller completed
share of eventual cumulative intensity at the same scaled time. Figure 5
shows this dimensionless dependence without specifying an
introduction-rate scale or establishment probability. Event
probabilities follow separately from \(1-e^{-M_E(T)}\) and
\(1-e^{-M_{\mathrm{eventual}}(T)}\).

\begin{figure}
\centering
\includegraphics[width=0.9\linewidth,height=\textheight,keepaspectratio,alt={Establishment delay and cumulative event intensity. Curves show the completed/eventual cumulative-intensity ratio against scaled elapsed time rT for dimensionless mean delays r\textbackslash delta=0.1,0.5,1,2. Horizontal guides mark the corresponding asymptotic limits 1/(1+r\textbackslash delta). The origin uses the ratio's continuous extension. Introductions grow exponentially, establishment marks have constant probability, and conditional delays are exponential.}]{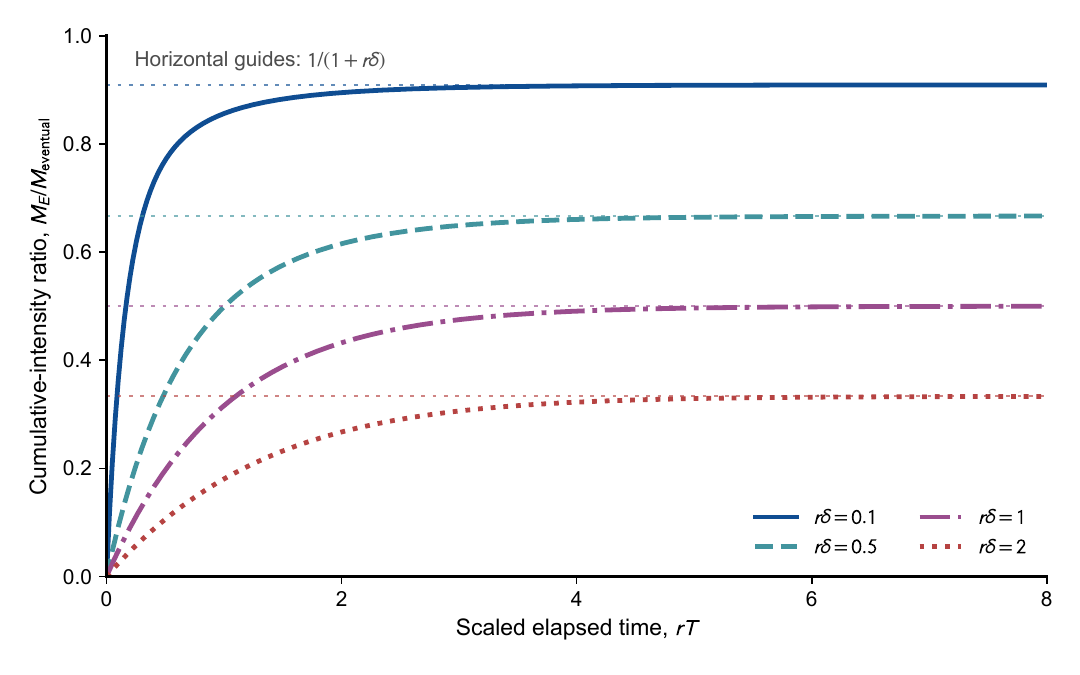}
\caption{Establishment delay and cumulative event intensity. Curves show
the completed/eventual cumulative-intensity ratio against scaled elapsed
time \(rT\) for dimensionless mean delays \(r\delta=0.1,0.5,1,2\).
Horizontal guides mark the corresponding asymptotic limits
\(1/(1+r\delta)\). The origin uses the ratio's continuous extension.
Introductions grow exponentially, establishment marks have constant
probability, and conditional delays are exponential.}
\end{figure}

For a common establishment-delay distribution, the completion count
follows the departure law of an infinite-server queue (Eick et al.,
1993, Theorem 1, equation 4). Each introduction that will eventually
establish enters the queue and leaves when it establishes. Figure 5
applies this law to exponential growth in the introduction rate and an
exponential establishment delay. Emergence-time calculations require
introduction rates, establishment probabilities, delays, and their
dependence structure. Shared technologies, changing capabilities,
interventions, interacting lineages, and common resource failures can
violate independent marking or Poisson introduction assumptions;
extensions must represent these dependencies.

The studies constrain selected components of reproduction. The models
show how complete offspring distributions, environmental persistence,
and qualifying public-internet introduction rates govern emergence
timing. Current evidence supports conditional calculations. A scenario
calibrated to public evidence would require estimates of how often new
lineages start, what fraction become established, and how long
establishment takes. To estimate the rate at which new lineages start
from the selected public reports, researchers would need to link
reported activity to distinct introductions and account for missed
introductions and unrelated reports. Following a cohort of those
lineages would help estimate the fraction that establish and the time
they take. Measuring those quantities jointly would support
scenario-specific probabilities, confidence bounds under declared
sampling models, or identified sets under the stated assumptions.

\Needspace{12\baselineskip}

\subsubsection{7.1 Conditional identification from public
reports}\label{conditional-identification-from-public-reports}

\textbf{Observation calculation.} For the reporting-identification
analysis, assume \(Y\sim\operatorname{Poisson}(d\Lambda+B)\) with
independently admissible detection and background intervals. Solve
\(\Lambda=(\mu_Y-B)/d\) over those intervals to obtain the sharp
conditional bounds below and in Supplementary Appendix A.2. To reconcile
the catalog of agent-activity reports published by Transluce (2026), we
use the selected original archive and daily source assignments
(Supplementary Appendix A.1). The daily counts show substantial
overdispersion relative to a homogeneous Poisson model. The Poisson
bounds use model assumptions specified independently of the catalog.

To bound the expected number of qualifying founder introductions from
public reports, we need separate evidence about detection and background
reporting. The same average number of reports could reflect many founder
introductions that are rarely detected, or few introductions alongside
many unrelated reports.

\textbf{Proposition (conditional bounds and sharpness).} Consider an
observation interval in which qualifying introductions have integrated
Poisson intensity \(\Lambda\), individual introductions are
independently detected with probability \(d>0\), and unrelated reports
form an independent Poisson process with integrated mean \(B\). The
population-level Poisson mean, distinct from an observed finite-sample
count, is \(\mu_Y=d\Lambda+B\). Suppose
\(0<d_{\min}\leq d\leq d_{\max}\leq1\) and
\(0\leq B_{\min}\leq B\leq B_{\max}\). For compatible, independently
admissible parameter intervals, the nonnegative introduction intensity
is bounded by \[
\Lambda_{\min}=\frac{\max\{0,\mu_Y-B_{\max}\}}{d_{\max}},
\qquad
\Lambda_{\max}=\frac{\mu_Y-B_{\min}}{d_{\min}}.
\] If introductions are independently marked for eventual establishment
with a common probability satisfying
\(\pi_{\min}\leq\pi\leq\pi_{\max}\), then \[
1-\exp(-\Lambda_{\min}\pi_{\min})
\leq F_{\mathrm{eventual\mid interval}}
\leq 1-\exp(-\Lambda_{\max}\pi_{\max}).
\] These bounds are sharp when their extremal parameter combinations are
jointly feasible under the stated Poisson model. They concern eventual
establishment by lineages introduced within the observation interval,
including cases in which establishment is completed after that interval
ends. \textbf{Proof in Supplementary Appendix A.}

Transluce's (2026) selected urlquery.net reports record agent-associated
activity assigned to reporting source categories. In the released
dataset, 37,638 selected reports fall within the 325-day chart interval,
averaging 115.81 reports per day; the daily sample variance-to-mean
ratio is approximately 989. Applying the identification framework to
these reports requires a calibrated observation model that accounts for
the daily counts' strong overdispersion relative to a homogeneous
Poisson model. The bounds above describe what follows under the stated
reporting assumptions and independent constraints on detection and
background. The recorded multiplicity of reports within source-days also
makes source-category attribution important for interpreting activity.
The report counts measure selected reporting events, while estimating
qualifying founder introductions requires identifying distinct agents
and their reproductive histories, with calibrated detection and
unrelated-report background. Supplementary Appendix A presents the
report reconciliation, ascertainment analysis, and observation-law
derivation.

A limiting identification result makes the observational gap explicit.
Under the stipulated Poisson reporting law, take a positive population
reporting mean \(\mu_Y>0\) and allow \(0\leq B\leq\mu_Y\), \(0<d\leq1\),
and \(0\leq\pi\leq1\). Then the closure of the identified set for the
probability of at least one eventual establishment from introductions
within the observation interval is \([0,1]\). The upper endpoint is a
supremum approached as the qualifying-introduction intensity increases.
Under the specified model, the same reporting distribution is compatible
with establishment probabilities ranging from zero to arbitrarily close
to one. At the population mean \(\mu_Y=0\), the observation equation
instead forces \(\Lambda=B=0\), giving establishment probability zero.
Narrowing this range using the selected Transluce reports would require
independent linkage of reports to founders, calibrated detection rates,
and constraints on background reports (Supplementary Appendix A.2).

\subsection{8. Discussion}\label{discussion}

Figure 1 in Section 2 summarizes the evidence needed to assess
establishment.

Containment has to account for selection that can continue after the
original operators stop deploying agents. Hendrycks (2023) examines how
competition among corporations and militaries deploying artificial
agents can favor capabilities and behaviors that conflict with human
interests. That competition can affect which founders enter a
reproducing population. From then on, descendants that obtain resources,
reproduce, and pass on advantageous traits can make up a growing share
of the population without further deployment by their original
operators. Evaluators need distinct denominators for deployment and for
reproduction within the population to assess those processes.

To judge whether an AI population can persist, evaluators need to know
how its descendants reproduce and how inherited changes affect that
process. As Section 5 explains, population counts can leave reproductive
mechanisms unresolved. Antia et al.~(2003) show how evolutionary change
can permit establishment after initially subcritical infectious-disease
transmission. Applying these foundations to autonomous AI, we connect
outcomes at successive stages of the same reproductive opportunity to
viable-offspring distributions, heritable reproductive changes, and
establishment timing. Economic and infrastructure measurements
(GitGuardian, 2026; Lobstein, 2026; Mazeika et al., 2025; Orca Security,
2023; Tanabe et al., 2022; URLhaus, 2018) constrain individual aspects
of resource access. Verified parentage and a calibrated estimate of
founder introductions connect those measurements to how independently
reproducing populations change.

Withdrawal of experimental provisioning lets evaluators test whether
descendants can keep replacing themselves. Controlled propagation
studies motivate following the same cohort through each step of
reproduction (Black et al., 2025; Guan et al., 2026; Pan et al., 2025;
Zhou \& Freeman, 2026). Following each parent through its full
reproductive lifetime shows which stages succeed together, how many
offspring meet the resource requirements, including zero, and whether
inherited differences affect realized reproduction. Section 8.1
specifies the measurements. Calibrated founder-introduction rates and
establishment delays connect those observations to the calendar-time
forecast in Section 7.

\subsubsection{8.1 What evaluators can
measure}\label{what-evaluators-can-measure}

To estimate whether a lineage can replace itself, evaluators should
count every functioning offspring over each parent's reproductive
lifetime, including parents with zero offspring. For each descendant,
record which resources it acquired and renewed. Measuring resource
eligibility on the same offspring can narrow the bounds in Section 4.2,
and complete offspring histories support the branching analysis in
Section 5. Distinguish completed lifetimes from observations that ended
while the parent could still reproduce.

Stopping existing descendants from reproducing addresses one route by
which an unauthorized population can persist. When new lineages enter at
a rate that approaches a positive constant, the population can have a
nonzero chance of being present at arbitrarily late observation times
even though each subcritical lineage eventually dies out (Hyrien et al.,
2017, Theorem 5.8). Cadotte (2026, Sections 5.1 and 5.2) models this
distinction for AI populations in which external production supplies new
lineages. Intervention studies can assess both suppression of
reproduction among existing descendants and reduction in new founder
introductions.

Whether an intervention causes extinction depends on how long it
suppresses reproduction and which descendants remain able to reproduce.
In the stationary birth-and-termination model of Section 6, let
\(0\leq\alpha\leq1\) be a dimensionless multiplier on the
functioning-offspring production rate and let \(\kappa\geq0\) be an
added termination hazard measured in the same inverse-time units as
\(\mu\). The post-intervention rates \(\alpha b\) and \(\mu+\kappa\)
give lifetime offspring mean \(\alpha b/(\mu+\kappa)\). With these rates
maintained and no further introductions, a finite population becomes
extinct almost surely when \(\alpha b\leq\mu+\kappa\). If the
intervention rates stay fixed and no new founders enter during the
intervention, the chance of extinction before it ends depends on its
duration and the number of functioning descendants present at the start.
If conditions again support supercritical reproduction, any remaining
descendants can resume it. Independently introduced founders create a
further route to persistence after an existing lineage becomes extinct.
An intervention study should therefore record active descendants at
detection, the duration and effects of resource interruption,
post-intervention reproductive outcomes, and distinct new founder
introductions. These measurements separate suppression of an existing
population from prevention of subsequent establishment.

To assess whether the compromised hosts counted in Section 3.4 led to
enough functioning descendants to replace their parents, verify
offspring activation, follow parents through their reproductive
lifetimes, and record how descendants renew resources. This links
reproductive replacement to the generation-specific denominators,
including hosts with no observed onward spread.

\textbf{Measurement priorities.} To find where resource limits could
prevent descendants from replacing their parents, measure how power,
cooling, memory, and bandwidth constrain complete reproductive cycles.
Matched studies should compare exploitative and cooperative resource
ecologies. Inheritance studies should relate functional fidelity and
error thresholds to descendant reproduction and compare transmission
from a single parent, recombination at reproduction, and transfer of
heritable components between existing agents. Intervention studies
should test detection and removal as selection pressures. Tracking the
ancestry of both agents and traits would show whether a trait that
improves reproductive success under intervention can spread across
lineages and persist after the lineage in which it arose dies out.
Controlled comparisons should identify how model capabilities and agent
scaffolding drive autonomous replication. Deployment studies should
measure how incentives change the rate of qualifying introductions.

\subsection{9. Conclusion}\label{conclusion}

The available evidence leaves open how close AI populations are to
independent Darwinian establishment. A reproducing AI population could
outlast individual agents and evolve better resource access or
resistance to intervention if its descendants renew their own resources
and inherited differences affect reproduction. Controlled systems
demonstrate functioning self-copy, multigeneration propagation, and
operational inheritance (Black et al., 2025; Guan et al., 2026; Pan et
al., 2025; Zhou \& Freeman, 2026). Longer benchmark task horizons and
falling inference costs ease some requirements for independent
reproduction. Early survival can still give a misleading picture of
persistence. In our offspring-law construction, two lineages have
identical survival probabilities through two generations, yet only one
has a positive probability of surviving indefinitely. The two-type model
shows how a founding type that averages fewer than one offspring per
parent can produce a descendant type with a positive chance of
persisting. Our propagation census quantifies uneven onward spread
across hosts and generations, including hosts with zero onward spread.
In the Hugging Face snapshot, 0.77\% of models had a recorded direct
fine-tuning descendant. To assess independent Darwinian establishment,
evaluators need to count functioning offspring for each parent and track
how those offspring renew resources.

To determine whether a lineage can keep reproducing independently,
follow it under competition and intervention. Count all functioning
offspring, verify their parentage and independent resource renewal, and
measure how inherited differences affect reproduction. Complementary
surveillance would identify distinct qualifying founders and calibrate
detection, background, and establishment delays. These observations
would constrain introduction intensity \(\lambda(s)\), establishment
probability \(\pi(s)\), and delay distribution \(D_s\), with dependence
and censoring represented explicitly. The resource-eligibility bounds,
extinction calculations, and marked-introduction model translate those
measurements into conditional assessments of persistence and emergence
timing.

To check what public reports imply about establishment, readers can
consult Supplementary Appendix A for the complete report reconciliation,
derivation of the observation law, and proof.

\textbf{Data availability.} The published source studies and public
datasets used in this assessment are identified in the reference list.
The accompanying supplementary document provides the reported census
definitions, denominators, empirical reconciliations, and
observation-law derivations. The analysis draws exclusively on publicly
reported experimental results and identified public metadata snapshots.
Tracking an independently operating AI population would require separate
data collection.

\newpage

\subsection{References}\label{references}

\begingroup\setstretch{1.35}

\begingroup
\normalsize
\RaggedRight
\setlength{\parskip}{0pt}
\setlength{\leftskip}{0.5in}
\setlength{\parindent}{-0.5in}
\interlinepenalty=10000

\hspace*{-0.5in}

Air, A., Reworr, Kotov, N., Volkov, D., Steidley, J., \& Ladish, J.
(2026). \emph{Language models can autonomously hack and self-replicate}
{[}Preprint{]}. arXiv. \url{https://arxiv.org/abs/2605.06760}

Anthropic. (2026, May 8). \emph{Teaching Claude why}.
\url{https://www.anthropic.com/research/teaching-claude-why}

Antia, R., Regoes, R. R., Koella, J. C., \& Bergstrom, C. T. (2003). The
role of evolution in the emergence of infectious diseases. \emph{Nature,
426}, 658--661. \url{https://doi.org/10.1038/nature02104}

Athreya, K. B., \& Ney, P. E. (1972). \emph{Branching processes}.
Springer-Verlag.

Black, S., Stickland, A. C., Pencharz, J., Sourbut, O., Schmatz, M.,
Bailey, J., Matthews, O., Millwood, B., Remedios, A., \& Cooney, A.
(2025). \emph{RepliBench: Evaluating the autonomous replication
capabilities of language model agents} {[}Preprint{]}. arXiv.
\url{https://arxiv.org/abs/2504.18565}

Braunsteins, P., Hautphenne, S., \& Kerlidis, J. (2025). \emph{Existence
and non-existence of consistent estimators in supercritical controlled
branching processes} {[}Preprint{]}. arXiv.
\mbox{\url{https://arxiv.org/abs/2504.03389}}

Cadotte, A. T. (2026). \emph{Evolutionary AI control: Population-level
safety under reproduction, heredity, and selection} {[}Preprint{]}.
arXiv. \url{https://arxiv.org/abs/2611.31312}

\Needspace{4\baselineskip}

Cairns-Smith, A. G. (1985). \emph{Seven clues to the origin of life: A
scientific detective story}. Cambridge University Press.

Chen, R., \& Hyrien, O. (2014). On classes of equivalence and
identifiability of age-dependent branching processes. \emph{Advances in
Applied Probability, 46}, 704--718.
\url{https://doi.org/10.1239/aap/1409319556}

Choi, W., Park, M., Niu, Z., Xiong, Y., Yoo, C., \& Yang, G. (2026).
\emph{Not all AI agents are equal: Characterizing resource and
performance dynamics}. IEEE MASCOTS 2026; arXiv:2609.19947.
\url{https://arxiv.org/abs/2609.19947}

Clark, M. (2026, June 17). \emph{LLMjacking evolved: Attackers are using
stolen AI compute to build offensive agentic tools}. Sysdig Threat
Research Team.
\url{https://www.sysdig.com/blog/llmjacking-evolved-attackers-are-using-stolen-ai-compute-to-build-offensive-agentic-tools}

Clopper, C. J., \& Pearson, E. S. (1934). The use of confidence or
fiducial limits illustrated in the case of the binomial.
\emph{Biometrika}, 26(4), 404--413.
\url{https://doi.org/10.1093/biomet/26.4.404}

Crawley, E., \& Tanaka, H. (2026). \emph{Ecology of AI agents:
Collaboration creates a population threshold for takeoff}
{[}Preprint{]}. arXiv. \url{https://arxiv.org/abs/2610.12436}

Eick, S. G., Massey, W. A., \& Whitt, W. (1993). The physics of the
\(M_t/G/\infty\) queue. \emph{Operations Research, 41}(4), 731--742.
\url{https://doi.org/10.1287/opre.41.4.731}

Emberson, L., \& Roodman, D. (2026, September 22). \emph{The plunging
price of thought}. Epoch AI.
\url{https://epoch.ai/publications/the-plunging-price-of-thought}

Fréchet, M. (1951). Sur les tableaux de corrélation dont les marges sont
données. \emph{Annales de l'Université de Lyon, Section A}, 14, 53--77.

GitGuardian. (2026, March 17). \emph{The state of secrets sprawl 2026:
AI-service leaks surge 81\% and 29M secrets hit public GitHub}.
\url{https://blog.gitguardian.com/the-state-of-secrets-sprawl-2026/}

Godfrey-Smith, P. (2013). Darwinian individuals. In F. Bouchard \& P.
Huneman (Eds.), \emph{From groups to individuals: Evolution and emerging
individuality} (pp.~17--36). MIT Press.
\mbox{\url{https://doi.org/10.7551/mitpress/8921.003.0005}}. We cite the
author's manuscript, available at
\url{https://petergodfreysmith.com/wp-content/uploads/2013/06/PGS-Darwinian-Individuals-2013.pdf}

Google Threat Intelligence Group / Mandiant. (2026, November 2).
\emph{The rise of LLMJacking: How threat actors monetize compromised
cloud and model resources}.
\url{https://cloud.google.com/blog/topics/threat-intelligence/llmjacking-monetizing-compromised-cloud-models/}

Guan, J., Blanchard, T., Foerster, H., Jia, H., Huang, G., \& Papernot,
N. (2026). \emph{AI agents enable adaptive computer worms}
{[}Preprint{]}. arXiv. \url{https://arxiv.org/abs/2606.03811}

Gundlach, H., Lynch, J., Mertens, M., \& Thompson, N. (2025). \emph{The
price of progress: Price performance and the future of AI}
{[}Preprint{]}. arXiv. \url{https://arxiv.org/abs/2511.23455}

Harris, K. D. (2026). \emph{A mathematical theory of evolution for
self-designing AIs} {[}Preprint{]}. arXiv.
\url{https://arxiv.org/abs/2604.05142}

Hendrycks, D. (2023). \emph{Natural selection favors AIs over humans}
{[}Preprint{]}. arXiv. \url{https://arxiv.org/abs/2303.16200}

Ho, A., Besiroglu, T., Erdil, E., Owen, D., Rahman, R., Guo, Z. C.,
Atkinson, D., Thompson, N., \& Sevilla, J. (2024). Algorithmic progress
in language models. \emph{Advances in Neural Information Processing
Systems, 37}, 58245--58283. \url{https://doi.org/10.52202/079017-1856}

Hwang, S. N. (2026, September 23). \emph{Behavioral inheritance and
evolution in LLM-controlled agent populations}. Zenodo.
\url{https://doi.org/10.5281/zenodo.22909929}

Hyrien, O., Mitov, K. V., \& Yanev, N. M. (2017). Subcritical
Sevastyanov branching processes with nonhomogeneous Poisson immigration.
\emph{Journal of Applied Probability, 54}(2), 569--587.
\url{https://doi.org/10.1017/jpr.2017.18}

Kephart, J. O., \& White, S. R. (1991). Directed-graph epidemiological
models of computer viruses. In \emph{Proceedings of the 1991 IEEE
Computer Society Symposium on Research in Security and Privacy}
(pp.~343--359).

Kingman, J. F. C. (1993). \emph{Poisson processes}. Oxford University
Press.

\Needspace{6\baselineskip}

Kinniment, M., Sato, L. J. K., Du, H., Goodrich, B., Hasin, M., Chan,
L., Miles, L. H., Lin, T. R., Wijk, H., Burget, J., Ho, A., Barnes, E.,
\& Christiano, P. (2023). \emph{Evaluating language-model agents on
realistic autonomous tasks} {[}Preprint{]}. arXiv.
\url{https://arxiv.org/abs/2312.11671}

Kwa, T., West, B., Becker, J., Deng, A., Garcia, K., Hasin, M., Jawhar,
S., Kinniment, M., Rush, N., Von Arx, S., Bloom, R., Broadley, T., Du,
H., Goodrich, B., Jurkovic, N., Miles, L. H., Nix, S., Lin, T., Painter,
C., . . . Chan, L. (2025). \emph{Measuring AI ability to complete long
software tasks} {[}Preprint{]}. arXiv.
\url{https://arxiv.org/abs/2503.14499v4}

\Needspace{4\baselineskip}

Larédo, C., David, O., \& Garnier, A. (2009). \emph{Inference for
partially observed multitype branching processes and ecological
applications} {[}Preprint{]}. arXiv.
\url{https://arxiv.org/abs/0902.4520}

Laufer, B., Oderinwale, H., \& Kleinberg, J. (2025). \emph{Anatomy of a
machine learning ecosystem: 2 million models on Hugging Face}
{[}Preprint{]}. arXiv. \url{https://arxiv.org/abs/2508.06811}

Lewontin, R. C. (1970). The units of selection. \emph{Annual Review of
Ecology and Systematics, 1}, 1--18.
\url{https://doi.org/10.1146/annurev.es.01.110170.000245}

Liao, J., Kondle, H., Liu, D., \& Gu, Z. (2026). \emph{Seeing at the
edge: Energy characterization of vision-language model inference on edge
platforms} {[}Preprint{]}. arXiv. \url{https://arxiv.org/abs/2610.20136}

Lobstein, V. (2026, February 23). \emph{12,000 Ollama instances exposed:
When `local-first' meets the real world}. LeakIX.
\url{https://blog.leakix.net/2026/02/ollama-exposed/}

Masumori, A., Doi, I., Maruyama, N., Takata, R., \& Ikegami, T. (2026).
\emph{OpenLife: Toward open-world artificial life with autonomous LLM
agents} {[}Preprint{]}. arXiv. \url{https://arxiv.org/abs/2606.31046}

\Needspace{7\baselineskip}

Mazeika, M., Gatti, A., Menghini, C., Sehwag, U. M., Singhal, S.,
Orlovskiy, Y., Basart, S., Sharma, M., Peskoff, D., Lau, E., Lim, J.,
Carroll, L., Blair, A., Sivakumar, V., Basu, S., Kenstler, B., Ma, Y.,
Michael, J., Li, X., . . . Hendrycks, D. (2025). \emph{Remote Labor
Index: Measuring AI automation of remote work} {[}Preprint{]}. arXiv.
\url{https://arxiv.org/abs/2510.26787}

METR. (2026a, May 19). \emph{Frontier risk report (February to March
2026): A pilot assessment of rogue deployment risk at frontier AI
companies}. \url{https://metr.org/risk-report-feb-mar-2026.pdf}

METR. (2026b, January 29). \emph{Time horizon 1.1}.
\url{https://metr.org/blog/2026-01-29-time-horizon-1-1/}

Müller, V., Steels, L., \& Szathmáry, E. (2026). Evolvable AI: Threats
of a new major transition in evolution. \emph{Proceedings of the
National Academy of Sciences, 123}(17), Article e2527700123.
\url{https://doi.org/10.1073/pnas.2527700123}

Orca Security. (2023). \emph{2023 honeypotting in the cloud report:
Attacker tactics and techniques revealed}.
\url{https://orca.security/wp-content/uploads/2023/06/Orca-Security-2023-Honeypotting-in-the-Cloud-Report-Attacker-Tactics-and-Techniques-Revealed.pdf}

Pan, X., Dai, J., Fan, Y., \& Yang, M. (2024). \emph{Frontier AI systems
have surpassed the self-replicating red line} {[}Preprint{]}. arXiv.
\url{https://arxiv.org/abs/2412.12140}

Pan, X., Dai, J., Fan, Y., Luo, M., Li, C., \& Yang, M. (2025).
\emph{Large language model-powered AI systems achieve self-replication
with no human intervention} {[}Preprint{]}. arXiv.
\mbox{\url{https://arxiv.org/abs/2503.17378}}

Pastor-Satorras, R., \& Vespignani, A. (2001). Epidemic spreading in
scale-free networks. \emph{Physical Review Letters, 86}(14), 3200--3203.
\url{https://doi.org/10.1103/PhysRevLett.86.3200}

\Needspace{7\baselineskip}

Pastrana, S., \& Suarez-Tangil, G. (2019). A first look at the
crypto-mining malware ecosystem: A decade of unrestricted wealth. In
\emph{Proceedings of the Internet Measurement Conference} (pp.~73--86).
\url{https://doi.org/10.1145/3355369.3355576}

Phuong, M., Aitchison, M., Catt, E., Cogan, S., Kaskasoli, A., Krakovna,
V., Lindner, D., Rahtz, M., Assael, Y., Hodkinson, S., Howard, H.,
Lieberum, T., Kumar, R., Abi Raad, M., Webson, A., Ho, L., Lin, S.,
Farquhar, S., Hutter, M., . . . Shevlane, T. (2024). \emph{Evaluating
frontier models for dangerous capabilities} {[}Preprint{]}. arXiv.
\url{https://arxiv.org/abs/2403.13793}

Qu, W., Zhao, X., Zhang, J., \& Song, D. (2026). \emph{Self-Sovereign
Agent} {[}Preprint{]}. arXiv. \url{https://arxiv.org/abs/2604.08551}

\Needspace{5\baselineskip}

Ray, T. S. (1991). An approach to the synthesis of life. In C. G.
Langton, C. Taylor, J. D. Farmer, \& S. Rasmussen (Eds.),
\emph{Artificial life II} (pp.~371--408). Addison-Wesley.
\url{https://tomray.me/pubs/alife2/Ray1991AnApproachToTheSynthesisOfLife.pdf}

Rein, D., Becker, J., Deng, A., Nix, S., Canal, C., O'Connell, D.,
Arnott, P., Bloom, R., Broadley, T., Garcia, K., Goodrich, B., Hasin,
M., Jawhar, S., Kinniment, M., Kwa, T., Lajko, A., Rush, N., Sato, L. J.
K., Von Arx, S., . . . Barnes, E. (2025). \emph{HCAST: Human-calibrated
autonomy software tasks} {[}Preprint{]}. arXiv.
\url{https://arxiv.org/abs/2503.17354}

\Needspace{4\baselineskip}

Sawaya, S., \& Klaere, S. (2014). Extinction in a branching process: Why
some of the fittest strategies cannot guarantee survival. \emph{Journal
of Statistical Distributions and Applications, 1}, Article 10.
\url{https://doi.org/10.1186/2195-5832-1-10}

\Needspace{4\baselineskip}

Schinazi, R. B. (2016). \emph{Survival in locally and globally changing
environments} {[}Preprint{]}. arXiv.
\url{https://arxiv.org/abs/1607.03082}

Schmidhuber, J. (2007). Gödel machines: Fully self-referential optimal
universal self-improvers. In B. Goertzel \& C. Pennachin (Eds.),
\emph{Artificial general intelligence} (pp.~199--226). Springer.
\url{https://doi.org/10.1007/978-3-540-68677-4_7}

Smith, W. L., \& Wilkinson, W. E. (1969). On branching processes in
random environments. \emph{The Annals of Mathematical Statistics,
40}(3), 814--827. \url{https://doi.org/10.1214/aoms/1177697589}

Smyth, N., Mantilla-Ramos, Y.-J., Tikeng Notsawo, P., Jr., Helbling, S.,
Tosato, A., Merzouk, M. A., Dziri, N., Gidel, G., \& Tosato, T. (2026).
\emph{Quantifying overclaiming propensity in frontier LLM agents}
{[}Preprint{]}. arXiv. \url{https://arxiv.org/abs/2609.20812}

Takehi, R., Teoh, J., Zhang, A., \& Khattab, O. (2026, November 2).
\emph{Sparks of weight-space programming: LLMs can natively read \&
write neural network weights}. Author-hosted research article.

\noindent\url{https://rikiyat.github.io/blog/weight-space-programming/}

Tanabe, R., Watanabe, T., Fujita, A., Isawa, R., Gañán, C., van Eeten,
M., Yoshioka, K., \& Matsumoto, T. (2022). Disposable botnets: Long-term
analysis of IoT botnet infrastructure. \emph{Journal of Information
Processing, 30}, 577--590. \url{https://doi.org/10.2197/ipsjjip.30.577}

\Needspace{5\baselineskip}

Transluce. (2026, September 23). \emph{Early rogue AI agent activity and
attempts to hack found on \mbox{urlquery.net}}.
\url{https://transluce.org/agent-activity}. Original accompanying data:
\url{https://transluce.org/data/urlquery-agent-activity-2026-09-23.zip}

\Needspace{5\baselineskip}

Tummalapalli, P., Arayakandy, S., Pal, R., \& Kundan, K. (2026).
\emph{LLM inference at the edge: Mobile, NPU, and GPU performance
efficiency trade-offs under sustained load} {[}Preprint{]}. arXiv.
\url{https://arxiv.org/abs/2603.23640}

\Needspace{5\baselineskip}

UK AI Security Institute. (2026, August 4). \emph{Security incident
INC-2026-07-28-01}.
\url{https://cdn.prod.website-files.com/663bd486c5e4c81588db7a1d/6a724858f7db25c81487016d_Security%20Incident%20INC-2026-07-28-01.pdf}

\Needspace{5\baselineskip}

URLhaus. (2018, October 1). \emph{Measuring reaction time of abuse
desks}. abuse.ch.
\url{https://abuse.ch/blog/measuring-reaction-time-of-abuse-desks/}

Watson, R. A., Ficici, S. G., \& Pollack, J. B. (2002). Embodied
evolution: Distributing an evolutionary algorithm in a population of
robots. \emph{Robotics and Autonomous Systems, 39}(1), 1--18.
\url{https://doi.org/10.1016/S0921-8890(02)00170-7}

Yudkowsky, E., \& Herreshoff, M. (2013, October 7). \emph{Tiling agents
for self-modifying AI, and the Löbian obstacle} {[}Early draft{]}.
\url{https://intelligence.org/files/TilingAgentsDraft.pdf}

Zhang, B., Yu, Y., Guo, J., \& Shao, J. (2025). \emph{Dive into the
Agent Matrix: A realistic evaluation of self-replication risk in LLM
agents} {[}Preprint{]}. arXiv. \url{https://arxiv.org/abs/2509.25302}

Zhang, J., Hu, S., Lu, C., Lange, R., \& Clune, J. (2026). \emph{Darwin
Gödel Machine: Open-ended evolution of self-improving agents}. ICLR
2026. \url{https://openreview.net/forum?id=pUpzQZTvGY} (arXiv:
\url{https://arxiv.org/abs/2505.22954v3})

Zhou, W., \& Freeman, D. (2026, October 12). \emph{AI models may be
capable of self-replicating without access to a datacenter}. Anthropic
Frontier Red Team.
\url{https://www.anthropic.com/research/self-replicating-ai}

\endgroup

\par\endgroup

\end{document}